\documentclass[lettersize,onecolumn]{IEEEtran}
\usepackage{amsfonts}
\usepackage{array}
\usepackage{subcaption} %
\usepackage[caption=false,font=normalsize,labelfont=sf,textfont=sf]{subfig}
\usepackage{textcomp}
\usepackage{stfloats}
\usepackage{url}
\usepackage{verbatim}
\usepackage{graphicx,cite}
\usepackage{subcaption}
\usepackage{booktabs} %

\usepackage{booktabs}
\usepackage{adjustbox}
\usepackage{makecell}

\usepackage{hyperref}
\usepackage{enumitem}
\usepackage{placeins}

\usepackage{amsmath}
\usepackage{amssymb}
\usepackage{mathtools}
\usepackage{amsthm,bm}

\usepackage{algorithm}
\usepackage{algorithmic}

\usepackage{algpseudocode}

\makeatletter
\providecommand*\sf@counterlist{}
\makeatother

\usepackage[capitalize,noabbrev]{cleveref}

\theoremstyle{plain}
\newtheorem{theorem}{Theorem}[section]
\newtheorem{proposition}[theorem]{Proposition}

\theoremstyle{definition}

\theoremstyle{remark}

\newcommand{\Hcal}{\mathcal H}

\newcommand{\tr}{\operatorname{tr}}

\ifCLASSINFOpdf
\else
\fi

\begin{document}
\title{Kernel Divergence-Maximizing Linear Projection for Supervised Dimensionality Reduction}

\author{Haodong Yang, Nandan Sriranga, Biao Chen, Venkata Gandikota, and Jithin Jagannath\thanks{An earlier version of this work was submitted to the 2027 IEEE International Conference on Acoustics, Speech and Signal Processing (ICASSP) and is currently under review.}\thanks{Haodong Yang, Nandan Sriranga, Biao Chen, and Venkata Gandikota are with the Department of Electrical Engineering and Computer Science, Syracuse University, Syracuse, NY 13244 USA.}\thanks{Jithin Jagannath is with ANDRO Computational Solutions, LLC, Rome, NY 13441 USA.}}

\markboth{}%
{}

\maketitle

\begin{abstract}
This paper develops kernel divergence-maximizing linear projection (KDMLP) for binary supervised dimensionality reduction. KDMLP extends divergence-maximizing linear projection (DMLP) to a reproducing kernel Hilbert space, seeking low-dimensional representations that retain discriminative information arising from both class-mean and class-covariance differences. Because finite-sample empirical covariance operators are generally singular in high- or infinite-dimensional feature spaces, we introduce ridge regularization and derive Gram-matrix formulations for the generalized eigenvalue problem, mean-dependent quantities, and out-of-sample projections. We further develop partially pooled DMLP and KDMLP, which shrink class-specific covariance estimates toward a common pooled estimate to control the bias–variance tradeoff induced by finite-sample covariance estimation. With no pooling, the framework reduces to regularized KDMLP; with complete pooling, the one-dimensional mean-protected formulation recovers regularized binary kernel Fisher discriminant analysis under matched covariance and ridge conventions. Experiments on synthetic and real datasets illustrate settings in which covariance-sensitive, multidirectional representations can improve classification, while also demonstrating the importance of tuning the target dimension and pooling strength to limit estimation noise.

\end{abstract}


\IEEEpeerreviewmaketitle

\section{Introduction}
\IEEEPARstart{D}{iscriminant} analysis can be traced back to Fisher's original work \cite{Fisher:36} in which he laid the foundation for linear discriminant analysis when studying the Iris species classification using four different features. The intuition behind Fisher's discriminant analysis (FDA) is to find coefficients that linearly combine the features to maximize the ratio between the mean difference and within-class standard deviation. While Fisher did not start out with a Gaussian model, it turns out that FDA is precisely the optimal statistic for classification if one assumes that the two Gaussian populations share an equal variance \cite{Hastie:book}. FDA, along with its various generalizations, in particular, its extension to the multi-class setting \cite{Rao:48}, has become extremely popular for classification problems. Not only does it possess the optimality property under the Gaussian model with equal variances, but its simplicity -- FDA only requires first- and second-order statistics of the data and involves only linear projection -- makes it a versatile approach for a broad range of applications. It is efficient to implement, provides a good generalization property in various data-driven applications, and has become a popular choice for supervised dimensionality reduction (SDR), i.e., when it is desirable to find a low-dimensional representation of data that preserves the label information.

There are drawbacks in Fisher's discriminant analysis  when used as an SDR scheme. It puts an undesired restriction on the projected subspace -- with $k$ classes, FDA necessarily leads to a $(k-1)$-dimensional subspace -- hence lacking the desired flexibility called for in various machine learning applications involving extremely high-dimensional data. More importantly, the within-class scatter used in FDA inevitably smooths out the covariance matrix difference in the low-dimensional subspace. In fact, Fisher pointed out in his original paper that ``if the variances of the two species are unequal, the frequency is somewhat overstated by this method''. While this may not be an acute issue in low-dimensional data with meaningful separation between population means, it can become extremely ineffective at preserving discriminative information when dealing with high-dimensional data with little or no separation in the mean but significant differences in the class covariance matrices \cite{divergence_max_linear/TIT.2025.3528340}.

There are two potential approaches to address this issue. One is to find a simple projection solution that preserves class-separating information in both mean and covariance differences between the two populations. The emphasis of a ``simple'' projection solution is to retain the computational efficiency and good generalization properties \cite{Abu-Mostafa:book}. One such approach is to explicitly find projections that maximize the Kullback-Leibler divergence (KLD) in the reduced subspace \cite{ortho_decom,divergence_max_linear/TIT.2025.3528340}. The proposed solutions also provide more flexibility for dimensionality reduction as the subspace dimension is not predetermined by the number of classes. Another approach, popularized by \cite{kernel_FDA}, is to apply the kernel trick \cite{ScholkopfSmola2002} so that FDA is implemented in a feature space to allow non-linear dimensionality reduction while preserving the simple and efficient computational approach of the linear projection scheme. While the authors did not explicitly address the issue of preserving discriminative information in variance difference, it is easy to see why the kernel trick helps: consider two normal populations: $x^1\sim \mathcal{N}(0,\sigma_1 I_d)$ and $x^2\sim \mathcal{N}(0,\sigma_2 I_d)$ with $\sigma_1\ll \sigma_2$. The nonlinear transformation $y=\|x\|^2$ will capture the variance difference, and this can be achieved by applying a simple polynomial kernel.

Motivated by the complementary strengths of the divergence maximizing linear projection (DMLP) approach \cite{divergence_max_linear/TIT.2025.3528340} and kernel-based nonlinear dimension reduction, we develop a kernelized version of the DMLP. The resulting kernel DMLP (KDMLP) method supports a flexible target dimension while preserving discriminative information contained in both the class mean vectors and covariance matrices. In contrast, although kernel FDA (KFDA) may capture covariance-related information indirectly through a nonlinear feature map, its Fisher criterion primarily emphasizes separation between feature-space class means relative to pooled within-class scatter. By directly accounting for differences between class covariance matrices, KDMLP is particularly well suited to problems in which complex second-order structure provides important discriminative information. %

\subsection{Related Work}

Through the use of the kernel trick, KDMLP provides a nonlinear dimensionality reduction (NLDR) approach while attaining the computational advantage of a linear projection method. NLDR has a long history, with early roots in distance-preserving embeddings such as multidimensional scaling and related stress-minimization formulations \cite{BorgGroenen2005MDS,Sammon1969}. Modern NLDR includes a substantial unsupervised literature on manifold learning \cite{Tenenbaum2000Isomap,Roweis2000LLE,Coifman2006Diffusion} and kernel methods such as kernel PCA \cite{Scholkopf1998KPCA}. In supervised settings, beyond FDA and KFDA, sufficient dimension reduction \cite{Li1991SIR} and kernelized variants such as kernel dimension reduction (KDR) \cite{FukumizuBachJordan2004KDR,FukumizuBachJordan2009KDR} seek low-dimensional representations that retain the information needed to predict the response. Related statistical approaches include supervised PCA \cite{Bair2006SPCA}, which identifies directions associated with the response, and partial least squares \cite{GeladiKowalski1986PLS}, which constructs directions having high covariance with the response. Neighborhood- and margin-based discriminative embeddings are represented by metric-learning methods such as neighborhood component analysis, large-margin nearest neighbor learning, and information-theoretic metric learning \cite{Goldberger2004NCA,Weinberger2009LMNN,Davis2007ITML}.

Beyond these projection-based statistical methods, supervised contrastive learning (SupCon) provides a complementary neural representation-learning approach \cite{khosla2020supervised}. SupCon trains a nonlinear encoder and projection head by encouraging representations of observations from the same class to be similar while separating representations from different classes. Its high-capacity formulation can capture complex nonlinear class structure and has achieved strong performance, particularly in visual classification. Unlike KDMLP, however, SupCon does not explicitly characterize discriminative information through differences between class mean and covariance matrices. Moreover, although its output dimension can be specified architecturally, it is not obtained by selecting a prescribed number of directions according to an explicit statistical divergence criterion. Training also generally requires iterative stochastic optimization, data augmentation, and a comparatively large number of trainable parameters. SupCon therefore serves as a useful non-FDA and non-spectral baseline for assessing whether KDMLP can preserve discriminative information in a compact and interpretable representation. Accordingly, our numerical experiments include a direct comparison between KDMLP and SupCon on both synthetic and real-world classification datasets.

\subsection{Main Challenges and Contributions}
\label{subsec:challenges_contributions}

\subsubsection{Kernelizing DMLP}

A key challenge to developing KDMLP is the implementation of DMLP on the feature space through kernel evaluations without explicitly manipulating feature vectors.
Let $\mathcal{X}$ denote the original sample space, $\mathcal{H}$ a reproducing kernel Hilbert space (RKHS), and $\phi:\mathcal{X}\rightarrow\mathcal{H}$ the feature map associated with a reproducing kernel $k$. The corresponding feature space may be high- or infinite-dimensional, making it impractical to construct or manipulate its mean vectors, covariance matrices, and projection directions explicitly.

Our first contribution is to reformulate DMLP in the feature space entirely in terms of finite-dimensional Gram matrices. A key step in DMLP is generalized eigen-decomposition \cite{HornJohnson2012} involving the two covariance matrices (c.f. Sec.~\ref{sec:SDR_linear}). We develop a procedure for solving the generalized eigen-decomposition problem on the feature space through the use of Gram matrices in the original sample space and the reproducing identity
\begin{align}
    k(x,x')=\langle \phi(x),\phi(x')\rangle_{\mathcal H}, \label{eq:RKHS}
\end{align}
where $\langle \cdot,\cdot\rangle_{\mathcal H}$ denotes inner product defined on the RKHS $\Hcal$.

Subsequently, the entire DMLP approach on the feature space was reformulated using the kernel trick, including the evaluation of mean-dependent quantities and the projections of new observations. Consequently, for any target dimensionality supported by the empirical RKHS representation, both DMLP algorithms can be implemented using kernel methods without the need to explicitly construct feature space coordinates. %

\subsubsection{Bias-variance trade-off}

A second, and more nuanced yet fundamental, issue is statistical rather than computational. In a data-driven setting, the underlying class distributions, and hence their population covariance matrices $\Sigma_1$ and $\Sigma_2$, are unknown and must be replaced by empirical estimates $\widehat\Sigma_1$ and $\widehat\Sigma_2$ computed from finite samples. Even when two populations share similar or identical covariance structures, independently estimated covariance matrices typically differ due to the inherent finite-sample nature of any data-driven applications. Consequently, observed differences in empirical covariance may reflect both genuine class-specific structures and finite-sample estimation errors. If a method relies too heavily on such empirical differences, it risks selecting ``covariance-sensitive directions" that capture estimation noise rather than genuine discriminative information, thereby degrading the model's performance on out-of-sample data, leading to poor generalization.

Consequently, dimensionality reduction methods sensitive to covariance exhibit a natural ``bias-variance" tradeoff \cite{Abu-Mostafa:book}. Retaining separate covariance estimates for each class preserves true differences in covariance and avoids imposing an ``equal covariance" structure when the population covariances meaningfully differ; however, this flexibility comes at the cost of higher estimation variance and an increased risk of overfitting. At the other extreme, one might replace the separate estimates with a single pooled covariance matrix; while this reduces estimation variance, it may introduce bias by suppressing valuable discriminative information derived from covariance differences. Thus, the most appropriate representation depends on the relative contributions of differences in class means versus class covariances, as well as the reliability of the empirical covariance estimates.

Our second contribution is the introduction of a partially pooled version of KDMLP. To control the extent to which class-specific covariance information influences the projection, we introduce a pooling parameter $\gamma$ that shrinks the two classes' covariance matrices toward a common pooled covariance matrix. Consequently, by varying $\gamma$, one obtains a family of kernel dimensionality reduction methods ranging from the original, covariance-sensitive form of KDMLP to a fully pooled form. This construction also clarifies the relationship between KDMLP and KFDA: at one extreme of the parameter range, the method reduces to the original KDMLP, whereas in the fully pooled case, the covariance difference vanishes, and the remaining mean-sensitive one-dimensional projection direction aligns with that of regularized binary KFDA.

The remainder of this paper is organized as follows. Section~\ref{sec:background} reviews two most relevant results: DMLP \cite{divergence_max_linear/TIT.2025.3528340} and KFDA \cite{kernel_FDA}. In Sections~\ref{sec:general_eigen_deco} and~\ref{sec:kernel_DMLP}, we derive the kernel generalized eigenvalue representation and develop the resulting KDMLP algorithms. Section~\ref{sec:partially_KDMLP} introduces the partially pooled KDMLP formulation and explores its connections to the original KDMLP and KFDA. Finally, Section~\ref{sec:numerical-experiment} presents numerical experiments evaluating these methods on synthetic and real datasets and comparing their performance with existing approaches.

\section{Background}
\label{sec:background}
This section reviews the two results most relevant to the present work: 1) the linear projection approach for divergence maximization, i.e., the DMLP algorithms presented in \cite{divergence_max_linear/TIT.2025.3528340};  and 2) KFDA \cite{kernel_FDA}.

\subsection{Divergence-Maximizing Linear Projection (DMLP)}
\label{sec:SDR_linear}
FDA is optimal for preserving discriminative information under the equal-variance Gaussian model. When the two classes share a common mean but have different covariance matrices, a new linear projection scheme was presented in \cite{ortho_decom} to maximize the $f$-divergence, of which the Kullback-Leibler divergence (KLD) is a special case. Focusing on KLD maximization and under the general Gaussian model with unequal means and covariance matrices, the authors in~\cite{divergence_max_linear/TIT.2025.3528340} proposed two SDR algorithms, which we review now.

Let $X\in\mathbb{R}^d$ denote a $d$-dimensional
random vector and consider a classification problem with $K= 2$ classes. Conditioned on class
$i\in\{1,2\}$, we assume $X \sim \mathcal{N}(\mu_i,\Sigma_i)$,
where $\mu_i\in\mathbb{R}^d$ and $\Sigma_i\in\mathbb{R}^{d\times d}$. The goal is to find an $r$-dimensional subspace with $r<d$ and a linear map from $\mathbb{R}^d$ to $\mathbb{R}^r$ that retains as much class-separating information as possible to optimize the classification performance using only the reduced-dimension samples in $\mathbb{R}^r$.

The KLD between $p_1$ and $p_2$ defined on the same space is
$D_{\mathrm{KL}}(p_1\|p_2)\;:=\;\mathbb{E}_{p_1}\!\left[\log\frac{p_1(X)}{p_2(X)}\right]$.
If $p_1=\mathcal N(\mu_1,\Sigma_1)$ and $p_2=\mathcal N(\mu_2,\Sigma_2)$ are
multivariate Gaussians in $\mathbb{R}^d$, then
\begin{equation}
D_{\mathrm{KL}}(p_1\|p_2)
=
\frac{1}{2}\Bigl[
\log\frac{\det(\Sigma_2)}{\det(\Sigma_1)}
-d
+\mathrm{tr}\!\bigl(\Sigma_2^{-1}\Sigma_1\bigr) +(\mu_2-\mu_1)^\top \Sigma_2^{-1}(\mu_2-\mu_1)
\Bigr],
\label{eq:KL_gaussian_full}
\end{equation}
where $\det(\cdot)$ and $\mathrm{tr}(\cdot)$ denote the determinant and trace, respectively.

Let the linear projection matrix be $A\in\mathbb{R}^{r\times d}$ with $r<d$, and define the reduced-dimension representation of $X\in \mathbb{R}^d$ to be $Z=AX\in\mathbb{R}^r$.
If $X$ follows either $p_1$ or $p_2$ with $p_i=\mathcal{N}(\mu_i,\Sigma_i)$, then $Z$ follows either $q_1$ or $q_2$ with $q_i=\mathcal{N}(A\mu_i, A\Sigma_i A^T)$. The corresponding KLD in $Z$ is now
\begin{equation}
\label{eq:KLDr}
\begin{aligned}
J_{\mathrm{lin}}(A)&:=D_{\mathrm{KL}}(q_1\|q_2)\\
&=\frac{1}{2}\Bigl[
\log\frac{\det(A\Sigma_2A^\top)}{\det(A\Sigma_1A^\top)}-r
+\mathrm{tr}\!\bigl((A\Sigma_2A^\top)^{-1}(A\Sigma_1A^\top)\bigr)\\
&\qquad +(A\mu_2-A\mu_1)^\top(A\Sigma_2A^\top)^{-1}(A\mu_2-A\mu_1)\Bigr].
\end{aligned}
\end{equation}

The DMLP developed in~\cite{divergence_max_linear/TIT.2025.3528340} seeks $A$ that maximizes $J_{\mathrm{lin}}(A)$.
The key observation exploited in~\cite{divergence_max_linear/TIT.2025.3528340} is that the KLD in equation \eqref{eq:KL_gaussian_full} decomposes into two terms; one is largely attributed to the mean difference, and the other comes only from the covariance difference:
$D_{\mathrm{KL}}(p_1\|p_2)=D_{\mu}(p_1\|p_2)+D_{\Sigma}(p_1\|p_2)$,
where
\begin{align}
D_{\mu}(p_1\|p_2)
&:=\frac12(\mu_2-\mu_1)^\top\Sigma_2^{-1}(\mu_2-\mu_1),\;
\label{eq:Dmu_def}\\
D_{\Sigma}(p_1\|p_2)
&:=\frac12\!\left[
\log\frac{\det(\Sigma_2)}{\det(\Sigma_1)}-d+\tr(\Sigma_2^{-1}\Sigma_1)
\right].
\label{eq:Dsigma_def}
\end{align}
With $r$ dimensions in the projected subspace, \cite{divergence_max_linear/TIT.2025.3528340} uses the following rule of thumb in separating the two regimes:
\begin{itemize}[itemsep=6pt, topsep=6pt]
    \item Large-$\mu$ regime: if $D_\mu (p_1\|p_2)\geq \frac{1}{r-1} D_\Sigma(p_1\|p_2)$.
    \item Small-$\mu$ regime: if $D_\mu(p_1\|p_2)< \frac{1}{r-1} D_\Sigma(p_1\|p_2)$.
\end{itemize}
For the large-$\mu$ regime, one can dedicate a single dimension to completely capture $D_\mu(p_1\|p_2)$ and use the procedure in \cite{ortho_decom} to find the $r-1$ directions that maximally preserve $D_\Sigma (p_1\|p_2)$. For the small-$\mu$ regime, the additivity of KLD with product measures allows one to decompose the KLD along orthogonal directions through a whitening process. The algorithm details for each regime are presented in Algorithms~\ref {alg:alg1_large_mu} and~\ref{alg:alg2_small_mu} respectively.

\begin{algorithm}[t]
\caption{Algorithm 1 (large-$\mu$ regime)}
\label{alg:alg1_large_mu}
\begin{enumerate}

\item \textbf{Input:} class means $\mu_1,\mu_2$, covariances $\Sigma_1,\Sigma_2$, target dimension $r$.

\item \textbf{Output:} projection matrix $A=[a_1,\ldots,a_r]^\top$.

\item Compute the first direction $a_1 = \Sigma_2^{-1}(\mu_2-\mu_1)$.

\item Solve generalized eigen decomposition
\begin{equation}
\Sigma_2 v \;=\; \lambda \Sigma_1 v,
\qquad \{(\lambda_i,v_i)\}_{i=1}^d .
\label{eq:alg1_gen_eig}
\end{equation}

\item Score each generalized eigenvalue using
\begin{equation}
g(\lambda)\;=\;\frac12\left(\ln\lambda-1+\frac{1}{\lambda}\right),
\qquad \lambda>0,
\quad g_i \;=\; g(\lambda_i).
\label{eq:g_lambda_def}
\end{equation}

\item Select indices $i_2,\ldots,i_r$ corresponding to the $r-1$ largest scores $\{g_i\}_{i=1}^d$.

\item Set $a_j \leftarrow v_{i_j}$ for $j=2,\ldots,r$.

\item Form the projection matrix $A \;=\; [a_1,\ldots,a_r]^\top$ .

\end{enumerate}
\end{algorithm}

\begin{algorithm}[t]
\caption{Small-$\mu$ DMLP}
\label{alg:alg2_small_mu}
\begin{enumerate}

\item \textbf{Input:} class means $\mu_1,\mu_2$,
positive-definite covariance matrices $\Sigma_1,\Sigma_2$,
and target dimension $1\leq r<d$.

\item \textbf{Output:} projection matrix
$A\in\mathbb R^{r\times d}$ and centering vector $\mu_1$.

\item Compute the whitened mean difference
\begin{equation}
\mu=\Sigma_1^{-1/2}(\mu_2-\mu_1).
\label{eq:mu2}
\end{equation}

\item Form and diagonalize the whitened covariance matrix:
\begin{equation}
\widetilde{\Sigma}
=\Sigma_1^{-1/2}\Sigma_2\Sigma_1^{-1/2}
=U\Lambda U^\top,
\qquad U^\top U=I_d.
\label{eq:sigma2}
\end{equation}

\item For each $i=1,\ldots,d$, compute
\begin{equation}
D_i:=g(\lambda_i)+\frac{(u_i^\top\mu)^2}{2\lambda_i},
\label{eq:score_si}
\end{equation}
where $g$ is defined in \eqref{eq:g_lambda_def}.

\item Select indices $i_1,\ldots,i_r$ corresponding to the
$r$ largest scores and set
$U_r=[u_{i_1},\ldots,u_{i_r}]$.

\item Return $A=U_r^\top\Sigma_1^{-1/2}$ and $\mu_1$.

\end{enumerate}
\end{algorithm}

After learning the projection matrix $A$ using Algorithm~\ref{alg:alg1_large_mu} or Algorithm~\ref{alg:alg2_small_mu}, we map a new observation $x\in\mathbb R^d$ to a reduced representation $s(x)\in\mathbb R^r$ as
\begin{equation}
s(x)=
\begin{cases}
Ax,
& \text{for Algorithm~\ref{alg:alg1_large_mu}},\\
A(x-\mu_1),
& \text{for Algorithm~\ref{alg:alg2_small_mu}}.
\end{cases}
\label{eq:Alg2_proj}
\end{equation}
In Algorithm~\ref{alg:alg2_small_mu}, $A=U_r^\top\Sigma_1^{-1/2}$ already incorporates the whitening transformation. The resulting vector $s(x)$ can be fed into a downstream classifier.

The DMLP generalizes FDA, reducing to it as a special case when the classes share a common covariance matrix \cite{divergence_max_linear/TIT.2025.3528340}. Furthermore, DMLP outperforms existing schemes in preserving class-separating information when both the means and covariance matrices differ between the two classes.

\subsection{Kernel FDA}
\label{sec:KFDA}
We briefly review KFDA~\cite{kernel_FDA}, which computes Fisher's linear discriminant in a feature space via the kernel trick.
Let $X_1=\{x_1^{(1)},\dots,x_{t_1}^{(1)}\}$ and $X_2=\{x_1^{(2)},\dots,x_{t_2}^{(2)}\}$
be samples from two different classes in $\mathbb{R}^d$. Let $X=X_1\cup X_2=\{x_1,\dots,x_t\}$ with $t=t_1+t_2$.
The KFDA uses a feature map $\phi:\mathbb{R}^d\to\mathcal{H}$ to map the samples into an RKHS $\mathcal{H}$, with an associated kernel $k(\cdot,\cdot)$. %
Define the class means, between-class, and within-class scatter matrices as
\begin{align}
\label{eq:KFDA_S_B_S_W}
m_i^\phi &:= \frac{1}{t_i}\sum_{x\in X_i}\phi(x),\qquad i\in\{1,2\}, \\
S_B^\phi & := (m_1^\phi-m_2^\phi)(m_1^\phi-m_2^\phi)^\top, \\
S_W^\phi & := \sum_{i=1}^2\ \sum_{x\in X_i}\bigl(\phi(x)-m_i^\phi\bigr)\bigl(\phi(x)-m_i^\phi\bigr)^\top.
\end{align}
KFDA seeks a direction $w\in\mathcal H$ that maximizes
\[
J_{FDA}(w)=\frac{\langle w,S_B^\phi w\rangle}{\langle w,S_W^\phi w\rangle}.
\]

For the empirical Fisher criterion, we may restrict $w$ to the span of the training features $w=\sum_{j=1}^{t}\alpha_j\phi(x_j), \; \alpha\in\mathbb R^t$.
Indeed, any component orthogonal to this span contributes neither to the between-class scatter nor to the within-class scatter. The two-class KFDA criterion can therefore be expressed in terms of $\alpha$ as
\begin{equation}
\langle w,S_B^\phi w\rangle_{\mathcal H} \;=\; \alpha^\top M \alpha ,
\qquad
\langle w,S_W^\phi w\rangle_{\mathcal H} \;=\; \alpha^\top N \alpha
\label{eq:kfda_MN}
\end{equation}
The matrices $M$ and $N$ are the between- and within-class scatter matrices of the feature vectors, both related to the Gram matrix $K\in\mathbb{R}^{t\times t}$, defined as %
\[
K_{ab} := k(x_a,x_b)=\langle \phi(x_a),\phi(x_b)\rangle_{\mathcal H},
\quad a,b\in\{1,\dots,t\}.
\]
Let $I_1,I_2$ be the index sets of samples in class~1 and class~2 with $|I_i|=t_i$, and denote by
$K_{:,I_i}\in\mathbb{R}^{t\times t_i}$ the corresponding submatrix of $K$.
Define $\mathbf m_i := \frac{1}{t_i}K_{:,I_i}\mathbf{1}_{t_i}\in\mathbb{R}^t,\quad i\in\{1,2\}$. The between-class scatter matrix is
$M := (\mathbf m_1-\mathbf m_2) (\mathbf m_1-\mathbf m_2)^\top$. %
Moreover, define centering matrices for each class as
\begin{equation}
    H_{t_i}\;:=\;I_{t_i}-\frac{1}{t_i}\mathbf{1}_{t_i}\mathbf{1}_{t_i}^\top,\; i\in\{1,2\}. \label{eq:centering}
\end{equation}
The within-class scatter matrix is $N:= \sum_{i=1}^{2} K_{:,I_i}\,H_{t_i}\,K_{:,I_i}^\top \in\mathbb{R}^{t\times t}$.
The FDA in $\mathcal{H}$ is equivalent to maximizing
\[
J_{KFDA}(\alpha)\;=\;\frac{\alpha^\top M\alpha}{\alpha^\top N\alpha}.
\]

The key to the development of KFDA is that all computations involved in computing FDA in the feature space are reduced to inner products between feature vectors $\langle \phi(x),\phi(x')\rangle_{\mathcal H}$. The reproducing property of $\mathcal{H}$, i.e., equation~(\ref{eq:RKHS}), ensures that one can evaluate the inner product by computing the kernel function in the original sample space. %

\section{Generalized Eigen Decomposition in Kernel Form}
\label{sec:general_eigen_deco}
This section formulates the generalized eigenvalue problem in feature space and shows how to solve it entirely through kernel evaluations.
Let $x_1, \ldots, x_\ell$ and $y_1, \ldots, y_m$ be vectors in $\mathbb{R}^d$, and construct the following data matrices:
\[
X = [x_1, \ldots, x_\ell] \in \mathbb{R}^{d\times \ell}, \quad Y = [y_1, \ldots, y_m] \in \mathbb{R}^{d\times m}.
\]

Let $\phi: \mathbb{R}^d \to \mathcal{H}$ be a feature map into an RKHS $\mathcal{H}$. We first define the uncentered feature vectors:
\[
\Psi_X = [\phi(x_1), \ldots, \phi(x_\ell)], \qquad \Psi_Y = [\phi(y_1), \ldots, \phi(y_m)].
\]

The corresponding empirical feature space means are $\widehat\mu_X^\phi = \frac{1}{\ell}\Psi_X\mathbf 1_\ell = \frac{1}{\ell}\sum_{i=1}^{\ell}\phi(x_i)$ and $\widehat\mu_Y^\phi = \frac{1}{m}\Psi_Y\mathbf 1_m = \frac{1}{m}\sum_{j=1}^{m}\phi(y_j)$.
Let $H_\ell = I_\ell-\frac{1}{\ell}\mathbf 1_\ell\mathbf 1_\ell^\top$ and $H_m = I_m-\frac{1}{m}\mathbf 1_m\mathbf 1_m^\top$ be the corresponding centering matrices defined in~\eqref{eq:centering}. In the remainder of this section, we use
\begin{equation}
\label{eq:feature_vector}
\Phi_X := \Psi_XH_\ell, \qquad \Phi_Y := \Psi_YH_m, \qquad \Phi = [\Phi_X,\Phi_Y]
\end{equation}
to denote the centered feature vectors. Thus, the column vectors of $\Phi_X$ and $\Phi_Y$ are $\phi(x_i)-\widehat\mu_X^\phi$ and $\phi(y_j)-\widehat\mu_Y^\phi$, respectively.

For $u,v\in\mathcal H$, define the rank-one tensor operator $u\otimes v:\mathcal H\to\mathcal H$ such that for any $f\in\mathcal H$, $(u\otimes v)f=\langle v,f\rangle_{\mathcal H}u$. Then, the empirical covariance matrices can be expressed as
\begin{equation}
\label{eq:sigma_12}
\widehat\Sigma_1 = \frac{1}{\ell}\Phi_X\Phi_X^*, \qquad \widehat\Sigma_2 = \frac{1}{m}\Phi_Y\Phi_Y^*.
\end{equation}

In a finite-dimensional real Hilbert space, after choosing an orthonormal basis, the rank-one operator $u\otimes v$ is represented by the standard outer-product matrix $uv^\top$. %
We want to solve the generalized eigen decomposition problem
\begin{equation}
\label{eq:gen_eigen}
\widehat\Sigma_2 u = \lambda \widehat\Sigma_1 u,
\end{equation}
through kernel evaluations using the original samples. %
Treating $\Phi_X:\mathbb R^\ell\to\mathcal H$ and $\Phi_Y:\mathbb R^m\to\mathcal H$ as linear operators, let $\Phi_X^*:\mathcal H\to\mathbb R^\ell$ and $\Phi_Y^*:\mathcal H\to\mathbb R^m$ denote their respective adjoint operators. Define the Gram matrices as follows:
\[
K_X := \Phi_X^*\Phi_X \in \mathbb{R}^{\ell\times\ell}, \qquad
K_Y := \Phi_Y^*\Phi_Y \in \mathbb{R}^{m\times m},
\]
\[
K_{XY} := \Phi_X^*\Phi_Y \in \mathbb{R}^{\ell\times m},\qquad
K_{YX} := \Phi_Y^*\Phi_X = K_{XY}^{*} \in \mathbb{R}^{m\times\ell}.
\]
Equivalently, each element of these Gram matrices is given by an inner product in $\mathcal H$. For example, the entries of the centered Gram matrices $K_X$, $K_Y$, and $K_{XY}$ are given by
\begin{equation}
\begin{aligned}
(K_X)_{ij}
&=\left\langle
\phi(x_i)-\widehat\mu_X^\phi,\,
\phi(x_j)-\widehat\mu_X^\phi
\right\rangle_{\mathcal H}, \; (K_Y)_{ij}
=\left\langle
\phi(y_i)-\widehat\mu_Y^\phi,\,
\phi(y_j)-\widehat\mu_Y^\phi
\right\rangle_{\mathcal H},\\
(K_{XY})_{ij}
&=\left\langle
\phi(x_i)-\widehat\mu_X^\phi,\,
\phi(y_j)-\widehat\mu_Y^\phi
\right\rangle_{\mathcal H}.
\end{aligned}
\label{eq:K}
\end{equation}

Let $\mathcal S=\operatorname{range}([\Phi_X, \Phi_Y])$ denote the combined centered sample span. Since both empirical covariance operators have range contained in $\mathcal S$, they vanish on $\mathcal S^\perp$. Hence, for any $u\in\mathcal H$ with orthogonal decomposition $u=u_{\mathcal S}+u_{\perp}, u_{\mathcal S}\in\mathcal S,\; u_{\perp}\in\mathcal S^\perp$. the empirical covariance terms depend only on $u_{\mathcal S}$ which $\widehat\Sigma_i u = \widehat\Sigma_i u_{\mathcal S}, \; i=1,2$. Therefore, the component $u_{\perp}$ belongs to the common null space of the empirical covariance operators and carries no information for the empirical covariance eigenvalue problem. We could discard this common-null component and choose each covariance projection direction to lie in $\mathcal S$, continuing to denote the resulting representation by $u$. Since $u\in\mathcal S$, it can always be written as
\begin{equation}
\label{eq:eigen_vector}
u \;=\; \Phi_X \alpha + \Phi_Y \beta, \qquad
\alpha \in \mathbb{R}^{\ell},\; \beta \in \mathbb{R}^{m}.
\end{equation}
The coefficient vectors $\alpha$ and $\beta$ need not be unique when $[\Phi_X,\Phi_Y]$ has a nontrivial null space, but different coefficient representations correspond to the same feature-space direction $u$.

Substituting \eqref{eq:eigen_vector} into \eqref{eq:gen_eigen} yields the following vector identity:
\[
\frac{1}{m}\,\Phi_Y\Phi_Y^{*}(\Phi_X\alpha + \Phi_Y\beta)
\;=\;
\lambda\,\frac{1}{\ell}\,\Phi_X\Phi_X^{*}(\Phi_X\alpha + \Phi_Y\beta).
\]
Left-multiplying both sides by $\Phi_X^{*}$ and $\Phi_Y^{*}$, respectively, gives:
{ \begin{align}
\frac{1}{m} K_{XY}K_{YX}\alpha + \frac{1}{m} K_{XY}K_Y\beta = \lambda\,\frac{1}{\ell} K_X^{2}\alpha + \lambda\,\frac{1}{\ell} K_X K_{XY}\beta,\label{eq:mul_phi_X}\\
\frac{1}{m} K_Y K_{YX}\alpha + \frac{1}{m} K_Y^{2}\beta
= \lambda\,\frac{1}{\ell} K_{YX}K_X\alpha  + \lambda\,\frac{1}{\ell} K_{YX}K_{XY}\beta.\label{eq:mul_phi_Y}
\end{align}}
Define the coefficient vector $c:=[\alpha^\top,\beta^\top]^\top \in\mathbb R^{\ell+m}$. and
{
\begin{equation}
\label{eq:gram_matrix}
A = \begin{bmatrix}
K_X^{2} & K_X K_{XY} \\
K_{YX} K_X & K_{YX}K_{XY}
\end{bmatrix}, \;
B = \begin{bmatrix}
K_{XY}K_{YX} & K_{XY}K_Y \\
K_Y K_{YX} & K_Y^{2}
\end{bmatrix}.
\end{equation}
}

In this case, \eqref{eq:mul_phi_X}--\eqref{eq:mul_phi_Y} are equivalent to a linear equation—specifically, another generalized eigenvalue problem involving the matrix pair $(A, B)$:
\begin{equation}
\label{eq:new_sys}
Bc=\theta Ac,
\qquad
\theta=\frac{\lambda m}{\ell}.
\end{equation}
Here, with $\Phi=[\Phi_X,\Phi_Y]$, the coefficient
matrices satisfy
$A=\ell\,\Phi^*\widehat\Sigma_1\Phi$ and
$B=m\,\Phi^*\widehat\Sigma_2\Phi$.
Thus, the rescaling between $\theta$ and $\lambda$
accounts for the covariance normalization factors
$1/\ell$ and $1/m$.

Both matrices are symmetric and positive semidefinite,
but they may be singular.
For a finite generalized eigenpair $(\theta,z)$, where $z=[\alpha^\top,\beta^\top]^\top$ and $z^\top Az>0$, the corresponding feature-space eigenpair is
\begin{equation}
\label{eq:gen_eig_sol}
\lambda=\frac{\ell}{m}\theta,
\qquad
u=\Phi_X\alpha+\Phi_Y\beta.
\end{equation}
The condition $z^\top Az>0$ ensures that $u$ is nonzero
and that its class-1 empirical variance,
$\langle u,\widehat\Sigma_1u\rangle_{\mathcal H}
=\ell^{-1}z^\top Az$, is positive.

\section{Kernel DMLP Algorithms}
\label{sec:kernel_DMLP}
We now develop regularized kernel versions of Algorithms~\ref{alg:alg1_large_mu} and~\ref{alg:alg2_small_mu}. For the two training classes $X_1$ and $X_2$, we work in $\mathcal E=\operatorname{range}([\Psi_{X_1}, \Psi_{X_2}])$, the finite-dimensional span of the uncentered training features. This space contains both empirical mean vectors and the ranges of both empirical covariance operators. In particular, it retains any component of the mean difference outside the combined centered sample span. Although $\mathcal E$ contains all training feature vectors, there may exist a nonzero direction $f\in\mathcal E$ along which all feature vectors from a given class have the same scalar projection. The empirical variance along this direction is then zero, equivalently $\widehat\Sigma_i f=0$. Thus, the empirical covariance operator of that class can be singular even when restricted to $\mathcal E$. This motivates the introduction of ridge regularization: for $\rho>0$, we define
\begin{equation}
\label{eq:ridge}
C_{i,\rho}:=\widehat\Sigma_i +\rho I, \qquad i\in\{1,2\}.
\end{equation}
Both regularized covariance operators are positive definite. The following KDMLP formulations use these operators in the generalized eigenvalue problem, inverse operations, and directional scores. This defines a regularized empirical criterion without requiring the unregularized covariance operators to be full rank.

\subsection{Effect of Ridge Regularization}
\label{subsec:ridge_regularization}
The role of the ridge term in \eqref{eq:ridge} can be understood through the variance ratio underlying the covariance score discussed in Section~\ref{sec:SDR_linear}. For a fixed non-zero direction $f \in \mathcal{E}$, the regularized ratio of the two variances is
\[
R_\rho(f)
:=
\frac{\langle f,C_{2,\rho}f\rangle_{\mathcal H}}
{\langle f,C_{1,\rho}f\rangle_{\mathcal H}}
=
1+
\frac{\langle f,(\widehat\Sigma_2-\widehat\Sigma_1)f
\rangle_{\mathcal H}}
{\langle f,\widehat\Sigma_1f\rangle_{\mathcal H}
+\rho\|f\|_{\mathcal H}^2}.
\]
When $f$ is a generalized eigenvector, this ratio equals the corresponding generalized eigenvalue. Since the denominator is positive, adding the same ridge term to both covariance operators does not alter which class exhibits greater variance along any fixed direction. Increasing $\rho$ causes the ratio to approach $1$, thereby reducing the difference in covariance along that direction.

In particular, consider a non-zero direction $f \in \mathcal{E}$ lying in the common null space of the two empirical covariance operators, such that $\widehat\Sigma_1f=\widehat\Sigma_2f=0$. The regularized operators satisfy
$C_{1,\rho}f=C_{2,\rho}f=\rho f$.
Consequently, the generalized eigenvalue corresponding to this direction is $\lambda=1$, and by the definition in \eqref{eq:g_lambda_def}, the covariance score is $g(1)=0$. Thus, the common ridge term ensures the generalized eigenvalue problem is well-defined without introducing a contribution to the covariance difference along directions where neither class exhibits empirical variation.

Nevertheless, directions in the common null space may still have mean differences, as the projections of the two datasets onto such a direction could be distinct constants. This information remains relevant to the "mean-sensitive directions" protected by Algorithm \ref{alg:alg1_large_mu} and to the mean-contribution term within the directional score \eqref{eq:score_si} used by Algorithm \ref{alg:alg2_small_mu}. Consequently, a direction should not be dismissed as uninformative simply because its generalized eigenvalue is $1$. Processing within the uncentered training span $\mathcal E$ preserves such mean-related information.

The ridge parameter preserves these interpretations regarding mean and covariance information, yet its magnitude influences the regularized variance ratio and the inverse covariance operator. Thus, the generalized eigenvectors, the ordering of directions, and the mean-sensitive directions may all depend on $\rho$. Both forms of KDMLP retain the scoring rules and selection principles of DMLP, applying them consistently to the regularized empirical covariance operator.

\subsection{kernel version of algorithm \ref{alg:alg1_large_mu}}

\subsubsection{Mean-sensitive direction through kernel evaluation}
Let $X_1=\{x_1^{(1)},\ldots,x_{t_1}^{(1)}\}$ and $X_2=\{x_1^{(2)},\ldots,x_{t_2}^{(2)}\}$ be samples drawn from two distributions $p_1$ and $p_2$, respectively. %
Recall that $\Psi_{X_1}$ and $\Psi_{X_2}$ denote the uncentered feature vectors, while $\Phi_{X_1}$ and $\Phi_{X_2}$ denote the corresponding centered feature vectors defined by~\eqref{eq:feature_vector} and~\eqref{eq:sigma_12}. Consequently, the empirical means in the feature space are $\mu_{X_1}^{\phi} = \frac{1}{t_1}\Psi_{X_1}\mathbf 1_{t_1}$ and $\mu_{X_2}^{\phi} = \frac{1}{t_2}\Psi_{X_2}\mathbf 1_{t_2}$, and the empirical covariance matrices are $\widehat\Sigma_1 = \frac{1}{t_1}\Phi_{X_1}\Phi_{X_1}^*$ and $\widehat\Sigma_2 = \frac{1}{t_2}\Phi_{X_2}\Phi_{X_2}^*$.

We first compute the mean-sensitive direction in the kernel version of Algorithm~\ref{alg:alg1_large_mu}. Let $\Delta\mu^\phi=\mu_{X_2}^{\phi}-\mu_{X_1}^{\phi}$ and $a_1=C_{2,\rho}^{-1}\Delta\mu^\phi$ where $C_{2,\rho}$ is defined in \ref{eq:ridge}. %
Thus $C_{2,\rho}a_1=\Delta\mu^\phi$, and, therefore
\begin{equation}
    \rho a_1=\Delta\mu^\phi -\frac{1}{t_2}\Phi_{X_2}\Phi_{X_2}^*a_1. \label{eq:rho}
\end{equation} With $K_{X_2}=\Phi_{X_2}^*\Phi_{X_2}$, premultiplying the defining equation by $\Phi_{X_2}^*$  yields $t_2^{-1}K_{X_2}\left(\Phi_{X_2}^*a_1\right) +\rho\left(\Phi_{X_2}^*a_1\right)=\Phi_{X_2}^*\Delta\mu^\phi$. Multiplying both sides by $t_2$ and rearranging terms yields
\[
\left(K_{X_2}+t_2\rho I_{t_2}\right) \left(\Phi_{X_2}^*a_1\right) =t_2\Phi_{X_2}^*\Delta\mu^\phi.
\]
Since $K_{X_2}$
is positive semidefinite and $\rho>0$, the matrix $K_{X_2}+t_2\rho I_{t_2}$ is invertible. Therefore,
\[
\Phi_{X_2}^*a_1 =t_2\left(K_{X_2}+t_2\rho I_{t_2}\right)^{-1} \Phi_{X_2}^*\Delta\mu^\phi.
\]
Substituting this expression into (\ref{eq:rho}) yields
\begin{equation}
\label{eq:large-mean-kernel-centered}
a_1 = \frac{1}{\rho}\left[\Delta\mu^\phi - \Phi_{X_2}\left(K_{X_2}+t_2\rho I_{t_2}\right)^{-1}\Phi_{X_2}^*\Delta\mu^\phi\right].
\end{equation}
The remaining inner products can be evaluated using the uncentered Gram blocks $K_{X_iX_j}^{(0)}:=\Psi_{X_i}^*\Psi_{X_j}$, since $\Phi_{X_2}^*\Delta\mu^\phi =H_{t_2}\left( \frac{1}{t_2}K_{X_2}^{(0)}\mathbf 1_{t_2} -\frac{1}{t_1}K_{X_2X_1}^{(0)}\mathbf 1_{t_1} \right)$.

For a new observation $w$, define $k_{X_i}^{(0)}(w) :=[k(x_1^{(i)},w),\ldots,k(x_{t_i}^{(i)},w)]^\top$ for $i\in\{1,2\}$, and let $k_{X_2}(w):=\Phi_{X_2}^*\phi(w) =H_{t_2}k_{X_2}^{(0)}(w)$.
Taking the inner product of \eqref{eq:large-mean-kernel-centered} with $\phi(w)$ gives
\[
s_1(w) =\rho^{-1}\langle\Delta\mu^\phi,\phi(w)\rangle_{\mathcal H} -\rho^{-1}\langle \Phi_{X_2}(K_{X_2}+t_2\rho I_{t_2})^{-1} \Phi_{X_2}^*\Delta\mu^\phi,\phi(w) \rangle_{\mathcal H}.
\]

For the first term, the empirical mean difference is $\Delta\mu^\phi =t_2^{-1}\Psi_{X_2}\mathbf 1_{t_2} -t_1^{-1}\Psi_{X_1}\mathbf 1_{t_1}$. Using $\Psi_{X_i}^*\phi(w)=k_{X_i}^{(0)}(w)$, we obtain
\[
\langle\Delta\mu^\phi,\phi(w)\rangle_{\mathcal H} =t_2^{-1}\mathbf 1_{t_2}^\top\Psi_{X_2}^*\phi(w) -t_1^{-1}\mathbf 1_{t_1}^\top\Psi_{X_1}^*\phi(w) =t_2^{-1}\mathbf 1_{t_2}^\top k_{X_2}^{(0)}(w) -t_1^{-1}\mathbf 1_{t_1}^\top k_{X_1}^{(0)}(w).
\]

For the second term, the adjoint relation and the symmetry of $(K_{X_2}+t_2\rho I_{t_2})^{-1}$ give $\langle \Phi_{X_2}(K_{X_2}+t_2\rho I_{t_2})^{-1} \Phi_{X_2}^*\Delta\mu^\phi,\phi(w) \rangle_{\mathcal H} =k_{X_2}(w)^\top (K_{X_2}+t_2\rho I_{t_2})^{-1} \Phi_{X_2}^*\Delta\mu^\phi$. Since $\Phi_{X_2}=\Psi_{X_2}H_{t_2}$ and $H_{t_2}^\top=H_{t_2}$, the remaining factor satisfies $\Phi_{X_2}^*\Delta\mu^\phi =H_{t_2}\Psi_{X_2}^* \left( t_2^{-1}\Psi_{X_2}\mathbf 1_{t_2} -t_1^{-1}\Psi_{X_1}\mathbf 1_{t_1} \right)$.
Using the uncentered Gram blocks $K_{X_iX_j}^{(0)}:=\Psi_{X_i}^*\Psi_{X_j}$, this becomes $\Phi_{X_2}^*\Delta\mu^\phi =H_{t_2}\left( t_2^{-1}K_{X_2}^{(0)}\mathbf 1_{t_2} -t_1^{-1}K_{X_2X_1}^{(0)}\mathbf 1_{t_1} \right)$.

Combining these expressions yields
\begin{equation}
\label{eq:a_1_repre}
s_1(w) = \frac{1}{\rho} \left( \frac{1}{t_2}\mathbf 1_{t_2}^\top k_{X_2}^{(0)}(w) -\frac{1}{t_1}\mathbf 1_{t_1}^\top k_{X_1}^{(0)}(w) \right) -\frac{1}{\rho}k_{X_2}(w)^\top \left(K_{X_2}+t_2\rho I_{t_2}\right)^{-1} H_{t_2} \left( \frac{1}{t_2}K_{X_2}^{(0)}\mathbf 1_{t_2} -\frac{1}{t_1}K_{X_2X_1}^{(0)}\mathbf 1_{t_1} \right).
\end{equation}
Thus, the mean-sensitive projection can be evaluated entirely through kernel quantities.

\subsubsection{Covariance-sensitive directions through kernel evaluation}

We next compute covariance-sensitive directions from $C_{2,\rho}u_i=\lambda_i C_{1,\rho}u_i$ on $\mathcal E$, choosing the generalized eigenvectors to satisfy $\langle u_i,C_{1,\rho}u_j\rangle_{\mathcal H}=\delta_{ij}$. Because both regularized covariance operators are positive definite, all generalized eigenvalues are positive and finite.

We follow the same coefficient-space construction used in \eqref{eq:new_sys}--\eqref{eq:gen_eig_sol}, now applying it to the regularized covariance operators on $\mathcal E$. Let $\Psi=[\Psi_{X_1},\Psi_{X_2}]$ and $G^{(0)}=\Psi^*\Psi$ denote the combined uncentered feature matrix and its Gram matrix, respectively.
Writing $u_i=\Psi z_i$ (we explicitly defined the eigenproblem on \(\mathcal E\), and \(\mathcal E\) is exactly the range of \(\Psi\)) and premultiplying $C_{2,\rho}u_i=\lambda_i C_{1,\rho}u_i$ by $\Psi^*$ gives $B_\rho z_i=\lambda_i A_\rho z_i$, where $A_\rho:=\Psi^*C_{1,\rho}\Psi$ and $B_\rho:=\Psi^*C_{2,\rho}\Psi$. The factors $1/t_1$ and $1/t_2$ are already included in these matrices through the covariance operators. Consequently, this kernel eigenproblem yields $\lambda_i$ directly, without the rescaling required in \eqref{eq:gen_eig_sol}.

Using the facts that $\Phi_{X_i}=\Psi_{X_i}H_{t_i}$ and $H_{t_i}$ is idempotent, i.e., $H_{t_i}^2=H_{t_i}$, we get $\widehat\Sigma_i=t_i^{-1}\Psi_{X_i}H_{t_i}\Psi_{X_i}^*$. This identity produces the class-specific centering blocks in $A_\rho$ and $B_\rho$. The ridge contributes $\rho G^{(0)}$, since $\Psi^*(\rho I)\Psi=\rho G^{(0)}$. The resulting block matrices are given explicitly in Algorithm~\ref{alg:alg1-kernel-simple}. Because the coefficient representation may be redundant, we solve the kernel eigenproblem on $\operatorname{range}(G^{(0)})$, where both $A_\rho$ and $B_\rho$ are positive definite. The feature-space normalization becomes $z_i^\top A_\rho z_j=\delta_{ij}$.

We rank the covariance-sensitive directions using $g(\lambda_i)$ defined in \eqref{eq:g_lambda_def}. Here, the generalized eigenvalues come from the regularized covariance operators.

This is the covariance contribution to the one-dimensional Gaussian KLD computed using the regularized variances. For $a_1\neq0$ and $r\leq\dim(\mathcal E)$, we consider the covariance directions in non-increasing order of $g(\lambda_i)$. Starting with $a_1$, we retain a direction only if it increases the span of the selected directions, until $r-1$ covariance directions have been added.

We use centered features to construct the covariance operators and uncentered features to represent directions in $\mathcal E$. Writing the selected covariance directions as $a_i=\Psi_{X_1}\alpha_i+\Psi_{X_2}\beta_i$, $i=2,\ldots,r$, their projections are
\begin{equation}
\label{eigen_vector_repre_1}
s_i(w):=\langle a_i,\phi(w)\rangle_{\Hcal} =\alpha_i^\top k_{X_1}^{(0)}(w) +\beta_i^\top k_{X_2}^{(0)}(w),
\qquad i=2,\ldots,r.
\end{equation}
The resulting representation is $s(w)=(s_1(w),\ldots,s_r(w))^\top$. The complete kernel computation is summarized in Algorithm~\ref{alg:alg1-kernel-simple}.

\begin{algorithm}[t]
\caption{Kernel version of
Algorithm~\ref{alg:alg1_large_mu}}
\label{alg:alg1-kernel-simple}

\textbf{Given:} training classes $X_1,X_2$, a kernel $k$, a regularization parameter $\rho>0$, a new observation $w$, and a target dimension $1\leq r\leq\operatorname{rank}(G^{(0)})$, where $G^{(0)}$ is defined below. For the large-mean case, assume $\Delta\mu^\phi\neq0$.

\begin{enumerate}

\item Form the uncentered Gram blocks $K_{X_iX_j}^{(0)}$, the kernel vectors $k_{X_i}^{(0)}(w)$, and the centering matrices $H_{t_i}=I_{t_i} -t_i^{-1}\mathbf 1_{t_i}\mathbf 1_{t_i}^\top$. Set $K_{X_2}=H_{t_2}K_{X_2}^{(0)}H_{t_2}$ and $k_{X_2}(w)=H_{t_2}k_{X_2}^{(0)}(w)$.

\item Compute the mean-sensitive coordinate:
\[
s_1(w) =\frac{1}{\rho} \left( \frac{1}{t_2}\mathbf 1_{t_2}^\top k_{X_2}^{(0)}(w) -\frac{1}{t_1}\mathbf 1_{t_1}^\top k_{X_1}^{(0)}(w) \right) -\frac{1}{\rho}k_{X_2}(w)^\top \left(K_{X_2}+t_2\rho I_{t_2}\right)^{-1} H_{t_2} \left( \frac{1}{t_2}K_{X_2}^{(0)}\mathbf 1_{t_2} -\frac{1}{t_1}K_{X_2X_1}^{(0)}\mathbf 1_{t_1} \right).
\]
If $r=1$, output $s(w)=(s_1(w))$.

\item For $r>1$, form the combined uncentered Gram matrix
\[
G^{(0)}= \begin{bmatrix}
K_{X_1}^{(0)} & K_{X_1X_2}^{(0)}\\
K_{X_2X_1}^{(0)} & K_{X_2}^{(0)}
\end{bmatrix},
\]
and the regularized coefficient matrices
\[
\begin{aligned}
A_\rho
&=G^{(0)}
\begin{bmatrix}
t_1^{-1}H_{t_1} & 0\\
0 & 0_{t_2\times t_2}
\end{bmatrix}
G^{(0)}+\rho G^{(0)},\\
B_\rho
&=G^{(0)}
\begin{bmatrix}
0_{t_1\times t_1} & 0\\
0 & t_2^{-1}H_{t_2}
\end{bmatrix}
G^{(0)}+\rho G^{(0)}.
\end{aligned}
\]

\item Restrict the coefficient space to $\operatorname{range}(G^{(0)})$, the span of the eigenvectors of $G^{(0)}$ associated with positive eigenvalues. On this space, solve
\[
B_\rho z_j=\lambda_j A_\rho z_j, \qquad z_i^\top A_\rho z_j=\delta_{ij}.
\]

\item Evaluate $g(\lambda_j)$ using \eqref{eq:g_lambda_def}
and consider the eigenvectors in non-increasing score order. Retain directions that, together with $a_1$, are linearly independent until $r-1$ covariance directions have been selected. Denote their coefficient vectors by $z_i=[\alpha_i^\top,\beta_i^\top]^\top$, $i=2,\ldots,r$.

\item Compute
$s_i(w)=\alpha_i^\top k_{X_1}^{(0)}(w)
+\beta_i^\top k_{X_2}^{(0)}(w)$,
$i=2,\ldots,r$,
and output $s(w)=(s_1(w),\ldots,s_r(w))^\top$.

\end{enumerate}
\end{algorithm}

\subsection{Kernel Version of Algorithm~\ref{alg:alg2_small_mu}}

We now analyze the scoring rule of Algorithm~\ref{alg:alg2_small_mu} for the regularized covariance matrix.
Let $v_i$ satisfy $C_{2,\rho}v_i=\lambda_i C_{1,\rho}v_i$ on $\mathcal E$, with normalization $\langle v_i,C_{1,\rho}v_j\rangle_{\mathcal H}=\delta_{ij}$. Define the corresponding whitened directions $u_i=C_{1,\rho}^{1/2}v_i$ and the whitened mean difference $\mu=C_{1,\rho}^{-1/2}\Delta\mu^\phi$, where $\Delta\mu^\phi=\mu_{X_2}^\phi-\mu_{X_1}^\phi$.We evaluate the directional score in \eqref{eq:score_si}
with $\eta_i=\langle u_i,\mu\rangle_{\mathcal H}$. In this kernel formulation, $u_i$ and $\mu$ belong to $\mathcal E\subseteq\mathcal H$, so the mean term uses the RKHS inner product.

Because $C_{1,\rho}$ is positive definite on $\mathcal E$, its inverse square root is well-defined and $C_{1,\rho}^{1/2}C_{1,\rho}^{-1/2}=I$. Since $\Delta\mu^\phi\in\mathcal E$, we therefore have
\begin{equation}
\label{eq:uiTmu_whiten_cancel}
\begin{aligned}
\langle u_i,\mu\rangle_{\mathcal H} =\left\langle C_{1,\rho}^{1/2}v_i, C_{1,\rho}^{-1/2}\Delta\mu^\phi \right\rangle_{\mathcal H} =\left\langle v_i,C_{1,\rho}^{1/2}C_{1,\rho}^{-1/2}\Delta\mu^\phi \right\rangle_{\mathcal H} =\langle v_i,\Delta\mu^\phi\rangle_{\mathcal H}.
\end{aligned}
\end{equation}
Thus, the mean contribution can be evaluated without explicitly constructing the whitened feature vectors.

Since $v_i\in\mathcal E=\operatorname{range}(\Psi)$, write $v_i=\Psi_{X_1}\alpha_i+\Psi_{X_2}\beta_i$. The empirical mean difference is $\Delta\mu^\phi =t_2^{-1}\Psi_{X_2}\mathbf 1_{t_2} -t_1^{-1}\Psi_{X_1}\mathbf 1_{t_1}$. Using the uncentered Gram blocks $K_{X_iX_j}^{(0)}=\Psi_{X_i}^*\Psi_{X_j}$ gives
\begin{equation}
\label{eq:uiTmu_gram}
\begin{aligned}
\langle u_i,\mu\rangle_{\mathcal H} =\langle v_i,\Delta\mu^\phi\rangle_{\mathcal H} =\alpha_i^\top
\left(
\frac{1}{t_2}K_{X_1X_2}^{(0)}\mathbf 1_{t_2} -\frac{1}{t_1}K_{X_1}^{(0)}\mathbf 1_{t_1} \right)+\beta_i^\top \left(\frac{1}{t_2}K_{X_2}^{(0)}\mathbf 1_{t_2} -\frac{1}{t_1}K_{X_2X_1}^{(0)}\mathbf 1_{t_1}
\right).
\end{aligned}
\end{equation}

The generalized eigenvalues and coefficient vectors are obtained from the same regularized kernel eigenproblem as in the preceding subsection: $B_\rho z_i=\lambda_i A_\rho z_i$ on $\operatorname{range}(G^{(0)})$, with $z_i=[\alpha_i^\top,\beta_i^\top]^\top$ and $z_i^\top A_\rho z_j=\delta_{ij}$. Consequently, both the covariance and mean contributions to $D_i$ can be computed using kernel quantities alone.

We select the indices $i_1,\ldots,i_r$ corresponding to the largest scores in the computed normalized eigenbasis. To match the class-1 centering in Algorithm~\ref{alg:alg2_small_mu}, the output coordinates are $s_j(w)=\langle v_{i_j}, \phi(w)-\mu_{X_1}^\phi\rangle_{\mathcal H}$, $j=1,\ldots,r$. This subtracts a fixed vector from all projected observations and does not change the directional divergence scores. The complete computation is given in Algorithm~\ref{alg:alg2-kernel}.

\begin{algorithm}[t]
\caption{Regularized kernel version of
Algorithm~\ref{alg:alg2_small_mu}}
\label{alg:alg2-kernel}

\textbf{Given:} training classes $X_1,X_2$, a kernel $k$, a regularization parameter $\rho>0$, a new observation $w$, and a target dimension $1\leq r\leq\operatorname{rank}(G^{(0)})$, where $G^{(0)}$ is defined below.

\begin{enumerate}

\item Form the uncentered Gram blocks $K_{X_iX_j}^{(0)}$ and kernel vectors $k_{X_i}^{(0)}(w) =[k(x_1^{(i)},w),\ldots,k(x_{t_i}^{(i)},w)]^\top$. Set $H_{t_i}=I_{t_i} -t_i^{-1}\mathbf 1_{t_i}\mathbf 1_{t_i}^\top$.

\item Construct
\[
G^{(0)}=
\begin{bmatrix}
K_{X_1}^{(0)} & K_{X_1X_2}^{(0)}\\
K_{X_2X_1}^{(0)} & K_{X_2}^{(0)}
\end{bmatrix},
\]
and
\[
\begin{aligned}
A_\rho
&=G^{(0)}
\begin{bmatrix}
t_1^{-1}H_{t_1} & 0\\
0 & 0_{t_2\times t_2}
\end{bmatrix}
G^{(0)}+\rho G^{(0)},\\
B_\rho
&=G^{(0)}
\begin{bmatrix}
0_{t_1\times t_1} & 0\\
0 & t_2^{-1}H_{t_2}
\end{bmatrix}
G^{(0)}+\rho G^{(0)}.
\end{aligned}
\]

\item Restrict the coefficient space to $\operatorname{range}(G^{(0)})$, the span of the eigenvectors of $G^{(0)}$ associated with positive eigenvalues. On this space, solve
\[
B_\rho z_i=\lambda_i A_\rho z_i, \qquad z_i^\top A_\rho z_j=\delta_{ij},
\]
where $z_i=[\alpha_i^\top,\beta_i^\top]^\top$ represents $v_i=\Psi_{X_1}\alpha_i+\Psi_{X_2}\beta_i$.

\item For each eigenvector, compute $\eta_i=\langle v_i,\Delta\mu^\phi\rangle_{\mathcal H}$ using \eqref{eq:uiTmu_gram}, and evaluate $D_i$ using \eqref{eq:score_si}.

\item Select indices $i_1,\ldots,i_r$ corresponding to the largest scores $D_i$. For $j=1,\ldots,r$, compute
\[
\begin{aligned}
s_j(w) =\alpha_{i_j}^\top
\left( k_{X_1}^{(0)}(w) -\frac{1}{t_1}K_{X_1}^{(0)}\mathbf 1_{t_1} \right) +\beta_{i_j}^\top \left( k_{X_2}^{(0)}(w) -\frac{1}{t_1}K_{X_2X_1}^{(0)}\mathbf 1_{t_1} \right).
\end{aligned}
\]
Output $s(w)=(s_1(w),\ldots,s_r(w))^\top$.

\end{enumerate}
\end{algorithm}

\section{Partially Pooled DMLP and KDMLP}
\label{sec:partially_KDMLP}

With finite training samples, empirical covariance differences may come from genuine covariance structure difference %
and finite-sample estimation error (c.f. discussions in Section~\ref{subsec:challenges_contributions}). Addressing this bias-variance trade-off, %
we introduce partially pooled versions of DMLP and KDMLP. Each class-specific covariance estimate is shrunk toward a common pooled within-class covariance, with a pooling parameter controlling the amount of class-specific covariance information retained. We first present this construction in the original data space and then derive its kernel implementation.

\subsection{Partially Pooled DMLP}

Let $\widetilde{\Sigma}_i$ denote the empirical covariance matrix of class $i$ in $\mathbb R^d$, computed from $t_i$ training observations with normalization $1/t_i$. Define the pooled within-class covariance by
\[
\widetilde{\Sigma}_{\mathrm{pool}} = \omega_1\widetilde{\Sigma}_1 + \omega_2\widetilde{\Sigma}_2, \qquad \omega_1,\omega_2\geq0, \qquad \omega_1+\omega_2=1.
\]
A natural choice is sample-size weighting $\omega_i=\frac{t_i}{t}, \; i=1,2, \; t=t_1+t_2 $.
With this normalization, each training observation contributes equally to the pooled covariance after centering by its own class mean.

We now use the pooled covariance as a reference toward which the two class-specific estimates can be shrunk. To control the amount of pooling, we introduce a parameter $\gamma\in[0,1]$ and combine each class-specific estimate with the pooled covariance, assigning them weights $1-\gamma$ and $\gamma$. We also add a ridge term $\rho I_d$, with $\rho>0$, to ensure that the resulting covariance matrices are invertible. This gives
\begin{equation}
\widetilde{\Sigma}_i^{(\gamma,\rho)} = (1-\gamma)\widetilde{\Sigma}_i +\gamma\widetilde{\Sigma}_{\mathrm{pool}} +\rho I_d, \qquad i=1,2.
\label{eq:shrunk-covariance}
\end{equation}

Since the combined covariance and ridge terms are identical in both estimates, they cancel each other out when we subtract the two estimates, yielding:
\begin{equation}
\label{eq:shrunk-difference}
\widetilde\Sigma_2^{(\gamma,\rho)} - \widetilde\Sigma_1^{(\gamma,\rho)} = (1-\gamma) \left( \widetilde\Sigma_2-\widetilde\Sigma_1 \right).
\end{equation}
As $\gamma$ increases, the two covariance estimates move closer together. The endpoint cases $\gamma=0$ and $\gamma=1$ clarify how this construction connects DMLP with FDA:
\begin{itemize}
    \item Case 1: $\gamma = 0$. In this case, $\widetilde\Sigma_i^{(0,\rho)} = \widetilde\Sigma_i+\rho I$, this is precisely the regularized DMLP.
    \item Case 2: $\gamma = 1$. In this case,  $\widetilde\Sigma_1^{(1,\rho)} =\widetilde\Sigma_2^{(1,\rho)}$.  The difference between the covariance terms vanishes. If we retain the mean term, the result is the Fisher criterion: $\frac12\frac{\left(w^\top(\widetilde\mu_2-\widetilde\mu_1)\right)^2}{w^\top\left(\widetilde\Sigma_{\mathrm{pool}}+\rho I\right)w}$. The direction achieving maximum separation is $w_{\mathrm{FDA}}\propto\left(\widetilde\Sigma_{\mathrm{pool}}+\rho I\right)^{-1}(\widetilde\mu_2-\widetilde\mu_1)$. Meanwhile, all generalized covariance eigenvalues become 1; thus, $g(\lambda_i)=g(1)=0$, and there are no longer any directions sensitive to covariance. Although the total score calculated along an arbitrary basis direction may still include a contribution from the means, the generalized eigenspace becomes degenerate in the case of complete pooling; once the Fisher direction is selected, the mean contribution—and consequently the divergence—is zero for all directions orthogonal to it with respect to the pooled covariance metric. Therefore, the endpoint of complete pooling encompasses only a single FDA discriminant direction.

\end{itemize}.

The preceding discussion shows that partial covariance pooling provides a unified framework connecting DMLP and FDA. By replacing each class-specific covariance matrix with a weighted combination of itself and the pooled covariance matrix, the pooling parameter continuously controls the amount of class-specific covariance information retained by the method. At one extreme, no pooling recovers the original DMLP formulation. At the other, complete pooling removes covariance differences entirely, reducing the problem to a regularized FDA formulation driven solely by mean separation.

\subsection{Kernel and Gram-matrix formulation}
To extend partial pooling to KDMLP, we apply the same construction to covariance operators in feature space and derive an implementation using the Gram-matrix representation developed in Section~\ref{sec:kernel_DMLP}. The corresponding procedures are summarized in Algorithms~\ref{alg:pooled-kernel-large-mu} and~\ref{alg:pooled-kernel-small-mu}.

For the two training classes $X_1$ and $X_2$, we use the feature representations in~\eqref{eq:feature_vector}--\eqref{eq:sigma_12}. Pooling acts on the empirical covariance operators $\widehat\Sigma_i$, which are constructed from the centered features $\Phi_{X_i}$, $i=1,2$. The mean term uses the uncentered features $\Psi_{X_i}$ through the empirical mean difference $\Delta\mu^\phi=\mu_{X_2}^\phi-\mu_{X_1}^\phi$.

As in Section~\ref{sec:kernel_DMLP}, we work in $\mathcal E=\operatorname{range}([\Psi_{X_1},\Psi_{X_2}])$, the span of the uncentered training features.  Using the same weights as in the original data space, we form the pooled covariance operator $\widehat\Sigma_{\mathrm{pool}}=\omega_1\widehat\Sigma_1+\omega_2\widehat\Sigma_2$. Applying the pooling and ridge construction in~\eqref{eq:shrunk-covariance}, with $\gamma\in[0,1]$ and $\rho>0$, gives
\[
C_{i,\gamma,\rho} =  \bigl((1-\gamma)\widehat\Sigma_i +\gamma\widehat\Sigma_{\mathrm{pool}}\bigr)  +\rho I, \qquad i=1,2.
\]
Here $I$ is the identity operator on $\mathcal E$. The positive ridge term ensures that both covariance operators are positive definite on this space.

To express this construction using the existing Gram matrices, we first rewrite the pooled operators in terms of the regularized covariance operators $C_{i,\rho}=\widehat\Sigma_i+\rho I$. Substituting the pooled covariance and using $\omega_1+\omega_2=1$ give
\[
\begin{aligned}
C_{1,\gamma,\rho} &=(1-\gamma\omega_2)C_{1,\rho} +\gamma\omega_2 C_{2,\rho},\\
C_{2,\gamma,\rho} &=\gamma\omega_1 C_{1,\rho} +(1-\gamma\omega_1)C_{2,\rho}.
\end{aligned}
\]
The coefficients in each expression sum to one, so the common ridge term $\rho I$ is included exactly once.

Joint cross-validation over the pooling parameter $\gamma$ and the target dimension $r$ yields a family of partially pooled KDMLP models. At complete pooling, an arbitrary generalized eigenbasis with all $\lambda_i=1$ need not concentrate the mean separation in a single direction. The fully pooled Fisher endpoint is therefore computed directly through Algorithm~\ref{alg:pooled-kernel-large-mu} with $r=1$.

For the mean-sensitive direction, the calculation for the partially pooled formulation follows Algorithm~\ref{alg:alg1-kernel-simple}, with $C_{2,\rho}$ replaced by $C_{2,\gamma,\rho}$. While the mean difference itself remains unchanged, the covariance operator used to compute the direction takes a partially pooled form. Consequently, $a_1^{(\gamma,\rho)}=C_{2,\gamma,\rho}^{-1}\Delta\mu^\phi$ satisfies $C_{2,\gamma,\rho}a_1^{(\gamma,\rho)}=\Delta\mu^\phi$.

Since $a_1^{(\gamma,\rho)}\in\mathcal E$, we express it as $a_1^{(\gamma,\rho)}=\Psi_{X_1}\alpha_\mu+\Psi_{X_2}\beta_\mu$. Using $\Delta\mu^\phi=t_2^{-1}\Psi_{X_2}\mathbf1_{t_2}-t_1^{-1}\Psi_{X_1}\mathbf1_{t_1}$ and premultiplying the defining equation by $\Psi^*$ gives
\begin{equation*}
B_{\gamma,\rho}
\begin{bmatrix}
\alpha_\mu\\
\beta_\mu
\end{bmatrix}
=
G^{(0)}
\begin{bmatrix}
-\mathbf1_{t_1}/t_1\\
\mathbf1_{t_2}/t_2
\end{bmatrix}.
\end{equation*}
The right-hand side is $\Psi^*\Delta\mu^\phi$. We choose the coefficient vector in $\operatorname{range}(G^{(0)})$, where this system has a unique solution.

The resulting mean-sensitive projection of a new observation $w$ is $s_1(w)=\alpha_\mu^\top k_{X_1}^{(0)}(w)+\beta_\mu^\top k_{X_2}^{(0)}(w)$, using the uncentered kernel vectors defined in Section~\ref{sec:kernel_DMLP}.

These two partially pooled KDMLP branches employ the same Gram-matrix quantities. Algorithm~\ref{alg:pooled-kernel-large-mu} combines the protected mean direction with $r-1$ additional covariance-sensitive directions, considered in non-increasing order of $g(\lambda_i)$. Algorithm~\ref{alg:pooled-kernel-small-mu} ranks the normalized generalized eigenvectors using the full directional divergence score
\[
D_i=\frac12\left(
\ln\lambda_i-1+
\bigl(1+|\langle v_i,\Delta\mu^\phi\rangle_{\mathcal H}|^2\bigr)/\lambda_i
\right).
\]
This is the scoring rule from Section~\ref{sec:kernel_DMLP}, with the covariance operators replaced by $C_{i,\gamma,\rho}$.

The mean-protected formulation requires $\Delta\mu^\phi\neq0$, since otherwise the proposed mean direction $a_1^{(\gamma,\rho)}$ is the zero vector. When the empirical means coincide, Algorithm~\ref{alg:pooled-kernel-small-mu} can instead be used for $\gamma<1$, with the directional score reducing to $D_i=g(\lambda_i)$ and therefore reflecting only covariance differences. If complete pooling is also applied ($\gamma=1$), both the means and the regularized covariances coincide, so the two Gaussian models have zero divergence in every projection direction.

We select the pooling parameter $\gamma$ and the target dimension $r$ jointly by cross-validation. Under the matching conditions in Proposition~\ref{prop:pooled-kdmlp-endpoints}, including $\gamma=1$ with $r=1$ makes regularized KFDA one of the candidates. If this candidate also uses the same feature centering and scaling, downstream learning procedure, and validation splits as the KFDA baseline, the best validation score over the search is at least the baseline score. This does not guarantee an improvement on independent test data. The corresponding numerical results are presented in Section~\ref{subsec:pooled_numerical_results}.

Let $\Psi$ and $G^{(0)}$ be the combined uncentered feature matrix and its Gram matrix, as defined in Section~\ref{sec:kernel_DMLP}. A direction in $\mathcal E$ can be parameterized as $v=\Psi z=\Psi_{X_1}\alpha+\Psi_{X_2}\beta$, where $z=[\alpha^\top,\beta^\top]^\top$. Recall that $A_\rho=\Psi^*C_{1,\rho}\Psi$ and $B_\rho=\Psi^*C_{2,\rho}\Psi$. Therefore, the representations of the partially pooled operators are
\begin{equation}
\label{eq:A-B-gamma-old-notation}
\begin{aligned}
A_{\gamma,\rho} &:=\Psi^*C_{1,\gamma,\rho}\Psi =(1-\gamma\omega_2)A_\rho +\gamma\omega_2 B_\rho,\\
B_{\gamma,\rho} &:=\Psi^*C_{2,\gamma,\rho}\Psi =\gamma\omega_1 A_\rho +(1-\gamma\omega_1)B_\rho.
\end{aligned}
\end{equation}
The ridge contribution in each matrix is $\rho G^{(0)}$, since $\Psi^*(\rho I)\Psi=\rho G^{(0)}$.

Writing $v_i=\Psi z_i$ and premultiplying $C_{2,\gamma,\rho}v_i =\lambda_i C_{1,\gamma,\rho}v_i$ by $\Psi^*$ gives
\begin{equation}
\label{eq:pooled-kernel-gep}
B_{\gamma,\rho}z_i =\lambda_i A_{\gamma,\rho}z_i.
\end{equation}
We solve this eigenproblem on $\operatorname{range}(G^{(0)})$, where both coefficient matrices are positive definite, and choose the normalization $z_i^\top A_{\gamma,\rho}z_j=\delta_{ij}$. This corresponds to $\langle v_i,C_{1,\gamma,\rho}v_j \rangle_{\mathcal H}=\delta_{ij}$. The covariance normalization factors $1/t_1$ and $1/t_2$ are already included, so the eigenproblem yields $\lambda_i$ directly without further rescaling.

\subsection{Connection with KDMLP and KFDA}
We now show that the partially pooled KDMLP at the two endpoints of $\gamma$ correspond respectively to KDMLP and KFDA.

\begin{proposition}[Endpoint equivalence of partially pooled KDMLP]
\label{prop:pooled-kdmlp-endpoints}
Suppose the partially pooled formulation and the regularized KDMLP formulations in Section~\ref{sec:kernel_DMLP} use the same kernel, working space $\mathcal E$, and ridge parameter $\rho>0$. At $\gamma=0$, the partially pooled formulations reduce to the corresponding regularized KDMLP formulations.

At $\gamma=1$, assuming $\Delta\mu^\phi\neq0$, the mean-protected formulation with $r=1$ returns the regularized Fisher direction associated with $C_{\mathrm{pool},\rho} =\widehat\Sigma_{\mathrm{pool}} +\rho I$. Thus, it agrees with regularized KFDA using the same pooled covariance operator and additive ridge, up to a nonzero scaling of the direction.
\end{proposition}

\begin{proof}
When $\gamma=0$, we have
$C_{i,0,\rho}=C_{i,\rho}$,
$A_{0,\rho}=A_\rho$, and
$B_{0,\rho}=B_\rho$.
Consequently, the generalized eigenproblem, mean-sensitive direction, and directional scores coincide with those of the corresponding regularized KDMLP formulations in Section~\ref{sec:kernel_DMLP}.

At $\gamma=1$, the two regularized covariance operators coincide: $C_{1,1,\rho}=C_{2,1,\rho} =C_{\mathrm{pool},\rho}$. Consequently, the protected mean direction becomes $a_1^{(1,\rho)} =C_{\mathrm{pool},\rho}^{-1}\Delta\mu^\phi$. Regularized KFDA maximizes $J_{\mathrm{KFDA}}(v) =|\langle v,\Delta\mu^\phi\rangle_{\mathcal H}|^2/ \langle v,C_{\mathrm{pool},\rho}v\rangle_{\mathcal H}$. By the Cauchy--Schwarz inequality, this criterion is maximized precisely when $v\propto C_{\mathrm{pool},\rho}^{-1}\Delta\mu^\phi$.

Therefore, when $r=1$, the direction of the mean-protected partially pooled KDMLP formulation aligns with the regularized KFDA direction. Furthermore, all generalized covariance eigenvalues equal $1$ at $\gamma=1$, so $g(\lambda_i)=0$. Any direction orthogonal to the Fisher direction in the $C_{\mathrm{pool},\rho}$ metric also has zero inner product with $\Delta\mu^\phi$. Thus, no additional divergence is retained along those directions.
\end{proof}

Endpoint analysis elucidates how partial pooling links KDMLP to KFDA. Next, we examine the resulting projections, including how regularization terms align in the complete pooling scenario and how mean and covariance information guides direction selection. Once these settings are established, the pooling parameter $\gamma$ and the target dimensionality $r$ can be jointly selected via cross-validation.

\begin{itemize}

\item %
In the case of complete pooling ($\gamma=1$), both classes of data share the same covariance operator $C_{\mathrm{pool},\rho}$. When $\Delta\mu^\phi \neq 0$, Algorithm \ref{alg:pooled-kernel-large-mu} explicitly computes
$a_1^{(1,\rho)}=C_{\mathrm{pool},\rho}^{-1}\Delta\mu^\phi$,
which is precisely the regularized Fisher direction. Thus, choosing $r=1$ recovers KFDA.

However, Algorithm \ref{alg:pooled-kernel-small-mu} selects a direction from the generalized eigenbasis. When $\gamma=1$, all generalized eigenvalues equal 1; consequently, the covariance eigenvalue problem does not determine a unique basis. In this scenario, the mean difference may be distributed across multiple basis vectors, and selecting the vector with the highest full directional score does not necessarily recover the Fisher direction. Given this, we restrict the application of this algorithm to cases where $\gamma < 1$, while employing Algorithm \ref{alg:pooled-kernel-large-mu} with $r=1$ at the full-pooling endpoint (i.e., when $\gamma=1$).

\item %
When $\Delta\mu^\phi\neq0$, the computation follows Algorithm~\ref{alg:alg1-kernel-simple}, but with $C_{2,\rho}$ replaced by $C_{2,\gamma,\rho}$. The mean difference itself remains unaffected by the pooling operation, whereas the covariance operator used to compute the direction takes the partially pooled form. Thus, $a_1^{(\gamma,\rho)}=C_{2,\gamma,\rho}^{-1}\Delta\mu^\phi$ satisfies $C_{2,\gamma,\rho}a_1^{(\gamma,\rho)}=\Delta\mu^\phi$.

Since $a_1^{(\gamma,\rho)}\in\mathcal E$, we express it as $a_1^{(\gamma,\rho)}=\Psi_{X_1}\alpha_\mu+\Psi_{X_2}\beta_\mu$. Using $\Delta\mu^\phi=t_2^{-1}\Psi_{X_2}\mathbf1_{t_2}-t_1^{-1}\Psi_{X_1}\mathbf1_{t_1}$ and left-multiplying the defining equation by $\Psi^*$, we obtain
\begin{equation*}
B_{\gamma,\rho}
\begin{bmatrix}
\alpha_\mu\\
\beta_\mu
\end{bmatrix}
=
G^{(0)}
\begin{bmatrix}
-\mathbf1_{t_1}/t_1\\
\mathbf1_{t_2}/t_2
\end{bmatrix}.
\end{equation*}
The right-hand side of the equation is precisely $\Psi^*\Delta\mu^\phi$. We choose a coefficient vector lying in $\operatorname{range}(G^{(0)})$, in which case the system of equations has a unique solution.

The resulting mean-sensitive projection of a new observation $w$ is
\[
s_1(w)
=
\alpha_\mu^\top k_{X_1}^{(0)}(w)
+
\beta_\mu^\top k_{X_2}^{(0)}(w),
\]
where the uncentered kernel vectors defined in Section \ref{sec:kernel_DMLP} are used.

\item %
The two combined KDMLP branches utilize the same Gram matrix quantities. Algorithm \ref{alg:pooled-kernel-large-mu} combines the mean-sensitive direction with $r-1$ additional covariance-sensitive directions; these directions are considered in non-increasing order of $g(\lambda_i)$ and are retained only if they expand the space spanned by the selected directions. Algorithm~\ref{alg:pooled-kernel-small-mu} ranks the normalized generalized eigenvectors using the full directional divergence score:
\[
D_i
=
\frac12\left(
\ln\lambda_i-1+
\frac{1+|\langle v_i,\Delta\mu^\phi\rangle_{\mathcal H}|^2}
{\lambda_i}
\right).
\]
This is the scoring rule defined in Section~\ref{sec:kernel_DMLP}, with the covariance operator replaced by $C_{i,\gamma,\rho}$.

When $\Delta\mu^\phi=0$, there are no non-zero mean directions to preserve. In this case, if $\gamma<1$, Algorithm~\ref{alg:pooled-kernel-small-mu} can be used, and the score simplifies to $D_i=g(\lambda_i)$. When $\Delta\mu^\phi=0$ and $\gamma=1$, the two regularized Gaussian models coincide; consequently, there are no longer any directions containing discriminative information.

\end{itemize}
In practice, the pooling parameter $\gamma$ and the target dimension $r$ are jointly selected via cross-validation. When the search space includes the KFDA candidate model corresponding to $\gamma=1$ and $r=1$ (with the kernel function, pooling weights, effective ridge parameter, feature centering and scaling, and subsequent learning pipeline held constant), the optimal score obtained under the same validation split will necessarily be no lower than the score of that candidate model. Corresponding simulation results are presented in Section~\ref{subsec:pooled_numerical_results}.

\begin{algorithm}[t]
\caption{Kernel Mean-Protected Partially Pooled KDMLP}
\label{alg:pooled-kernel-large-mu}

\textbf{Given}
training classes $X_1,X_2$, a kernel $k$,
weights $\omega_i\geq0$ with $\omega_1+\omega_2=1$,
$\gamma\in[0,1]$, ridge $\rho>0$,
an input $w$, and a target dimension
$1\leq r\leq\operatorname{rank}(G^{(0)})$.
Assume $\Delta\mu^\phi\neq0$ and require $r=1$
when $\gamma=1$.

\begin{enumerate}

\item
Form the uncentered Gram blocks
$K_{X_iX_j}^{(0)}
=[k(x_p^{(i)},x_q^{(j)})]_{p,q}$,
the kernel vectors
$k_{X_i}^{(0)}(w)
=[k(x_1^{(i)},w),\ldots,k(x_{t_i}^{(i)},w)]^\top$,
and the centering matrices
$H_{t_i}
=I_{t_i}-t_i^{-1}\mathbf1_{t_i}\mathbf1_{t_i}^\top$.
Set
$G^{(0)}
=\begin{bmatrix}
K_{X_1}^{(0)} & K_{X_1X_2}^{(0)}\\
K_{X_2X_1}^{(0)} & K_{X_2}^{(0)}
\end{bmatrix}$.

\item
Construct
\begin{equation*}
\begin{aligned}
A_{\gamma,\rho}
&=G^{(0)}
\begin{bmatrix}
\frac{1-\gamma\omega_2}{t_1}H_{t_1} & 0\\
0 & \frac{\gamma\omega_2}{t_2}H_{t_2}
\end{bmatrix}
G^{(0)}+\rho G^{(0)},\\
B_{\gamma,\rho}
&=G^{(0)}
\begin{bmatrix}
\frac{\gamma\omega_1}{t_1}H_{t_1} & 0\\
0 & \frac{1-\gamma\omega_1}{t_2}H_{t_2}
\end{bmatrix}
G^{(0)}+\rho G^{(0)}.
\end{aligned}
\end{equation*}
Restrict all coefficient solves to
$\operatorname{range}(G^{(0)})$.

\item
Solve
\begin{equation*}
B_{\gamma,\rho}
\begin{bmatrix}
\alpha_\mu\\
\beta_\mu
\end{bmatrix}
=
G^{(0)}
\begin{bmatrix}
-\mathbf1_{t_1}/t_1\\
\mathbf1_{t_2}/t_2
\end{bmatrix}.
\end{equation*}
Compute
$s_1(w)
=\alpha_\mu^\top k_{X_1}^{(0)}(w)
+\beta_\mu^\top k_{X_2}^{(0)}(w)$.
If $r=1$, return $s(w)=(s_1(w))$.

\item
Solve $B_{\gamma,\rho}z_j =\lambda_j A_{\gamma,\rho}z_j$, with $z_i^\top A_{\gamma,\rho}z_j=\delta_{ij}$.
Consider the eigenvectors in non-increasing order of $g(\lambda_j)$, defined in \eqref{eq:g_lambda_def}.

Retain a coefficient vector only if it increases
the span of
$\begin{bmatrix}\alpha_\mu\\\beta_\mu\end{bmatrix}$
and the previously retained vectors.
Stop after selecting $r-1$ additional vectors,
and denote them by
$z_i=[\alpha_i^\top,\beta_i^\top]^\top$,
$i=2,\ldots,r$.

\item
Compute
$s_i(w)
=\alpha_i^\top k_{X_1}^{(0)}(w)
+\beta_i^\top k_{X_2}^{(0)}(w)$,
$i=2,\ldots,r$,
and return $s(w)=(s_1(w),\ldots,s_r(w))^\top$.

\end{enumerate}
\end{algorithm}

\begin{algorithm}[t]
\caption{Kernel Partially Pooled KDMLP}
\label{alg:pooled-kernel-small-mu}

\textbf{Given}
training classes $X_1,X_2$, a kernel $k$,
weights $\omega_i\geq0$ with $\omega_1+\omega_2=1$,
$\gamma\in[0,1)$, ridge $\rho>0$,
an input $w$, and a target dimension
$1\leq r\leq\operatorname{rank}(G^{(0)})$.

\begin{enumerate}

\item
Form the uncentered Gram blocks
$K_{X_iX_j}^{(0)}
=[k(x_p^{(i)},x_q^{(j)})]_{p,q}$,
the kernel vectors
$k_{X_i}^{(0)}(w)
=[k(x_1^{(i)},w),\ldots,k(x_{t_i}^{(i)},w)]^\top$,
and the centering matrices
$H_{t_i}
=I_{t_i}-t_i^{-1}\mathbf1_{t_i}\mathbf1_{t_i}^\top$.
Set
$G^{(0)}
=\begin{bmatrix}
K_{X_1}^{(0)} & K_{X_1X_2}^{(0)}\\
K_{X_2X_1}^{(0)} & K_{X_2}^{(0)}
\end{bmatrix}$.

\item
Construct
\begin{equation*}
\begin{aligned}
A_{\gamma,\rho}
&=G^{(0)}
\begin{bmatrix}
\frac{1-\gamma\omega_2}{t_1}H_{t_1} & 0\\
0 & \frac{\gamma\omega_2}{t_2}H_{t_2}
\end{bmatrix}
G^{(0)}+\rho G^{(0)},\\
B_{\gamma,\rho}
&=G^{(0)}
\begin{bmatrix}
\frac{\gamma\omega_1}{t_1}H_{t_1} & 0\\
0 & \frac{1-\gamma\omega_1}{t_2}H_{t_2}
\end{bmatrix}
G^{(0)}+\rho G^{(0)}.
\end{aligned}
\end{equation*}

\item
Solve
$B_{\gamma,\rho}z_i
=\lambda_i A_{\gamma,\rho}z_i$
on $\operatorname{range}(G^{(0)})$,
with
$z_i^\top A_{\gamma,\rho}z_j=\delta_{ij}$.
Write
$z_i=[\alpha_i^\top,\beta_i^\top]^\top$,
representing
$v_i=\Psi_{X_1}\alpha_i+\Psi_{X_2}\beta_i$.

\item
For each normalized generalized eigenvector from Step~3,
compute $\langle v_i,\Delta\mu^\phi\rangle_{\mathcal H}$
using~\eqref{eq:uiTmu_gram}.
Then evaluate $D_i$ using~\eqref{eq:score_si}, with
$u_i^\top\mu$ replaced by
$\langle v_i,\Delta\mu^\phi\rangle_{\mathcal H}$
and $\lambda_i$ taken from the partially pooled eigenproblem.

\item
Select the indices $i_1,\ldots,i_r$ corresponding to the $r$ largest scores $D_i$ in the computed normalized eigenbasis. Following the class-1 centering convention of Algorithm~\ref{alg:alg2-kernel}, compute for $j=1,\ldots,r$
\begin{equation*}
\begin{aligned}
s_j(w) =\langle v_{i_j},\phi(w)-\mu_{X_1}^\phi\rangle_{\mathcal H} =\alpha_{i_j}^\top \left( k_{X_1}^{(0)}(w) -\frac1{t_1}K_{X_1}^{(0)}\mathbf1_{t_1} \right) +\beta_{i_j}^\top \left( k_{X_2}^{(0)}(w) -\frac1{t_1}K_{X_2X_1}^{(0)}\mathbf1_{t_1} \right).
\end{aligned}
\end{equation*}
Return $s(w)=(s_1(w),\ldots,s_r(w))^\top$.

\end{enumerate}
\end{algorithm}

\section{Numerical Experiments}
\label{sec:numerical-experiment}

We evaluate KDMLP on synthetic and real-world classification tasks. The synthetic experiments examine covariance-based class separation and finite-sample estimation error. The real-data experiments examine sensitivity to the target dimension $r$ and compare KDMLP with KFDA and SupCon.

Each experiment has two stages. In stage~1, a dimensionality-reduction method constructs a low-dimensional representation. In stage~2, a classifier is fitted to that representation. The classifier is a support vector machine (SVM) or logistic regression, as specified for each experiment. A stage~1 kernel refers to the kernel used by KDMLP or KFDA to construct the representation.

We distinguish large-$\mu$ KDMLP (Algorithm~\ref{alg:alg1-kernel-simple}) from small-$\mu$ KDMLP (Algorithm~\ref{alg:alg2-kernel}). These names identify the two algorithmic branches.

The kernel families considered below are linear, Gaussian radial basis function (RBF), Laplacian, polynomial, and sigmoid kernels. Each experiment specifies its candidate set.

When comparing KDMLP and SupCon, both methods produce representations with the same final dimension $r$. We refer to this as dimension matching. It fixes the number of coordinates supplied to the classifier; the learned representations may differ.

SupCon uses an encoder $h_\psi:\mathbb R^{d_{\mathrm{in}}} \to\mathbb R^{128}$ and a projection head $g_\xi:\mathbb R^{128}\to\mathbb R^{64}$. Let $\mathcal I$ index the views in a minibatch, and let $y_i$ denote the class label of view $i$. For an anchor view $i$, define $A(i)=\mathcal I\setminus\{i\}$ and $P(i)=\{p\in A(i):y_p=y_i\}$. The supervised contrastive loss is
\begin{equation}
\ell_i = -\frac{1}{|P(i)|} \sum_{p\in P(i)} \log \frac{\exp(q_i^\top q_p/\tau)} {\sum_{a\in A(i)}\exp(q_i^\top q_a/\tau)}, \qquad \tau=0.07,
\end{equation}
where $q_i$ is the normalized projection-head output.

The 64-dimensional projection head is discarded after contrastive training. To obtain an $r$-dimensional representation, PCA is fitted to the 128-dimensional training encodings and then applied to the held-out encodings. Thus, $r$ is the dimension used for classification, rather than the projection-head dimension.

Binary KFDA yields at most one nonzero discriminative direction. Its one-dimensional accuracy is therefore displayed as a constant reference when comparing with KDMLP for $r>1$.

\subsection{Synthetic Gaussian Experiments}
\label{sec:synthetic-gaussian-experiments}

\subsubsection{One-dimensional comparison with KFDA.}
We first consider two classes of Gaussian distributions in $\mathbb{R}^{220}$ that share the same population mean but possess distinct, full-rank covariance matrices. Consequently, the separability of these distributions arises entirely from their second-order statistical structures; in Algorithm~\ref{alg:alg2-kernel}, KDMLP employs the approach designed for the small-$\mu$ regime. The experiment involves a total of 1,320 training samples and 5,000 test samples. With the use of antithetic sampling \cite{RobertCasella2004}, the resulting empirical class means are virtually zero ($\|\widehat\mu_1\|\approx4.02\times10^{-16}$ and $\|\widehat\mu_2\|\approx5.03\times10^{-16}$), while the traces of the empirical covariance matrices are $\operatorname{tr}(\widehat\Sigma_1)=223.84$ and $\operatorname{tr}(\widehat\Sigma_2)=554.44$, respectively.

For each Stage-1 kernel function, both KFDA and KDMLP retain a single direction and fit an SVM to the resulting scalar representation (with hyperparameters selected via cross-validation on the training data). Table~\ref{tab:gaussian1d-results} shows that KDMLP outperforms KFDA for each kernel function.

\begin{table}[t]
\centering
\caption{One-dimensional synthetic Gaussian test accuracy under matched
Stage-1 kernels.}
\label{tab:gaussian1d-results}
\setlength{\tabcolsep}{5pt}
\renewcommand{\arraystretch}{1.12}

\begin{tabular*}{\columnwidth}{
    @{\extracolsep{\fill}}
    l l r r
    @{}
}
    \toprule
    Ker. & Parameter & KFDA & KDMLP \\
    \midrule

    Lin.
    & --
    & \(0.6352\)
    & \(\mathbf{0.7136}\) \\

    RBF
    & \(\gamma=2.59\times10^{-3}\)
    & \(0.9988\)
    & \(\mathbf{0.9996}\) \\

    Lap.
    & \(\gamma=2.59\times10^{-3}\)
    & \(0.9752\)
    & \(\mathbf{0.9998}\) \\

    Poly
    & \makecell[l]{
        \(\mathrm{degree}=2,\ \gamma=2.59\times10^{-3},\)
        \(c=1\)
      }
    & \(0.6470\)
    & \(\mathbf{0.7000}\) \\

    Sig.
    & \(\gamma=2.59\times10^{-3},\ c=0\)
    & \(0.6468\)
    & \(\mathbf{0.7046}\) \\

    \bottomrule
\end{tabular*}
\end{table}

\subsubsection{Dimension-matched comparison with SupCon.}
\label{subsec:gaussian-supcon}
We next use a Gaussian model with a small mean gap and a large covariance gap:
\begin{equation}
X\mid Y=1\sim\mathcal N(-0.1v,\Sigma_1), \qquad X\mid Y=2\sim\mathcal N(0.1v,\Sigma_2), \quad \Sigma_1=\frac{A_1^\top A_1}{d}, \qquad \Sigma_2=2.5\frac{A_2^\top A_2}{d},
\end{equation}
Here, $d=220$, $v$ is a random unit vector, and the elements of $A_1$ and $A_2$ are independent standard Gaussian variables. We have $\|\mu_2-\mu_1\|_2=0.2$ and $\|\Sigma_2-\Sigma_1\|_{\mathrm F}=45.538$. Across two experimental runs, each data class comprises 320 training samples, 1,200 test samples, and 2,400 independent reference observations. KDMLP searches over the five aforementioned Stage-1 kernel functions, whereas SupCon employs dimensionality reduction via PCA fitted on the training data; both representations are evaluated using the same logistic regression probe for $r\in\{1,\ldots,6\}$ and assessed via three-fold cross-validation.
\begin{table}[t]
\centering
\caption{Mean Gaussian test accuracy over two repetitions at the same final
dimension \(r\).}
\label{tab:gaussian-supcon-same-r}
\renewcommand{\arraystretch}{1.12}

\begin{tabular*}{0.78\columnwidth}{
    @{\extracolsep{\fill}}
    c c c c
    @{}
}
    \toprule
    \(r\)
    & \makecell{KDMLP large-\(\mu\)}
    & \makecell{KDMLP small-\(\mu\)}
    & SupCon \\
    \midrule

    \(1\) & \(\mathbf{0.9992}\) & \(0.5752\) & \(0.9471\) \\
    \(2\) & \(\mathbf{0.9992}\) & \(0.5967\) & \(0.9479\) \\
    \(3\) & \(\mathbf{0.9992}\) & \(0.6121\) & \(0.9475\) \\
    \(4\) & \(\mathbf{0.9992}\) & \(0.6375\) & \(0.9469\) \\
    \(5\) & \(\mathbf{0.9990}\) & \(0.6365\) & \(0.9483\) \\
    \(6\) & \(\mathbf{0.9990}\) & \(0.6406\) & \(0.9492\) \\

    \bottomrule
\end{tabular*}
\end{table}

To assess the reliability of the estimated covariance difference, we compare the covariance estimates obtained from the training and independent reference samples after applying the same fitted transformation. We use $m$ to identify the representation method: large-$\mu$ KDMLP, small-$\mu$ KDMLP, or SupCon. For class $i\in\{1,2\}$, $\widehat\Sigma_{i,\mathrm{tr}}^{(m,r)}$ and $\widehat\Sigma_{i,\mathrm{ref}}^{(m,r)}$ denote the corresponding sample covariance matrices in the $r$-dimensional representation. We measure their covariance-gap discrepancy by
\begin{equation}
E_{\Delta\Sigma}^{(m,r)} =
\left\| (\widehat\Sigma_{2,\mathrm{tr}}^{(m,r)} - \widehat\Sigma_{1,\mathrm{tr}}^{(m,r)}) - (\widehat\Sigma_{2,\mathrm{ref}}^{(m,r)} - \widehat\Sigma_{1,\mathrm{ref}}^{(m,r)}) \right\|_{\mathrm F}.
\end{equation}
In this finite-dimensional space, the Frobenius norm is equivalent to the Hilbert-Schmidt norm. Since the learned coordinate systems operate on different scales, the absolute values should be interpreted relative to the dimension $r$ within the same method, rather than serving as a basis for direct ranking across different methods.

\begin{figure*}[!htbp]
\centering
\begin{subfigure}[t]{0.49\textwidth}
\centering
\includegraphics[width=0.74\linewidth]{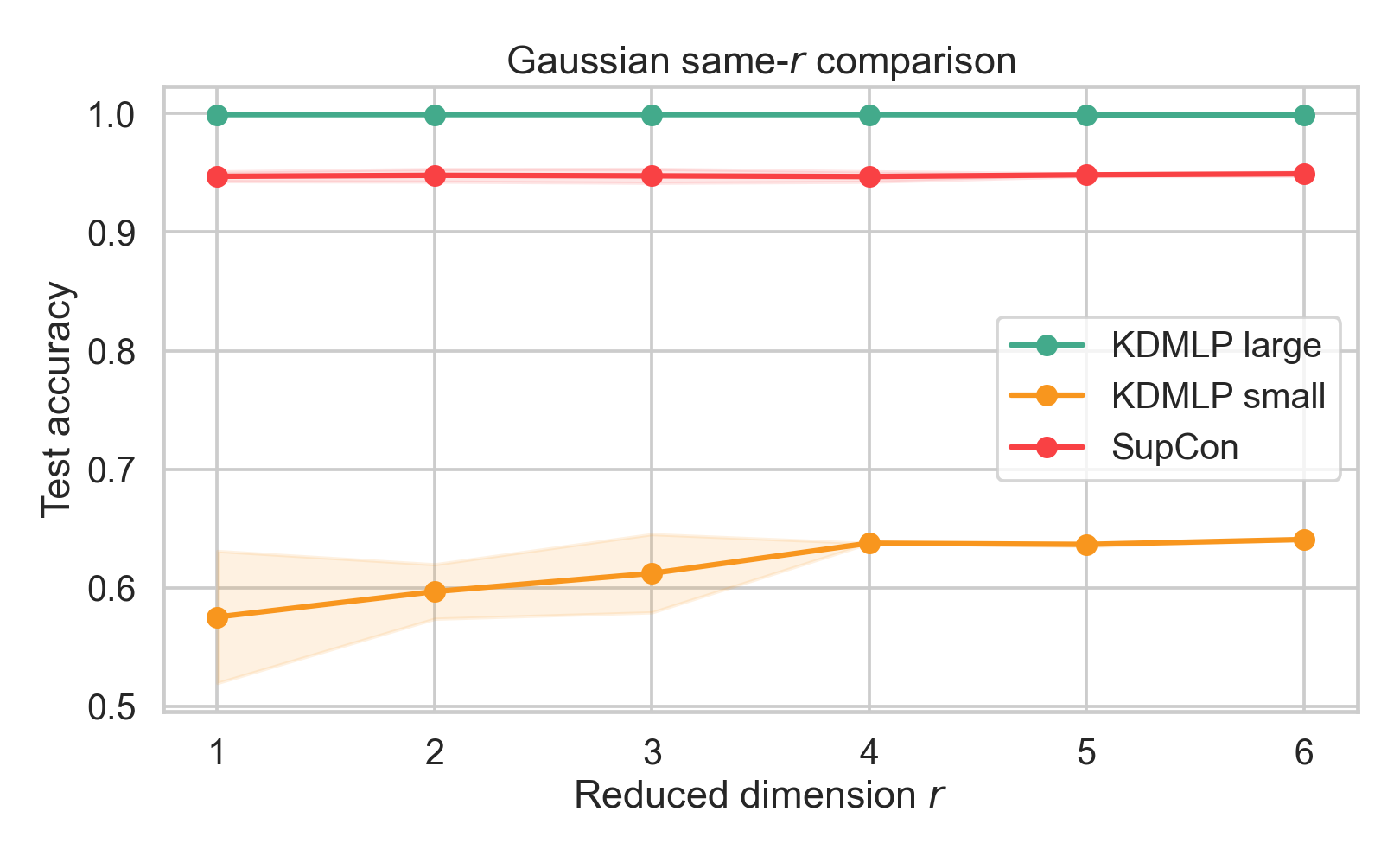}
\caption{Dimension-matched test accuracy.}
\end{subfigure}
\hfill
\begin{subfigure}[t]{0.49\textwidth}
\centering
\includegraphics[width=0.74\linewidth]{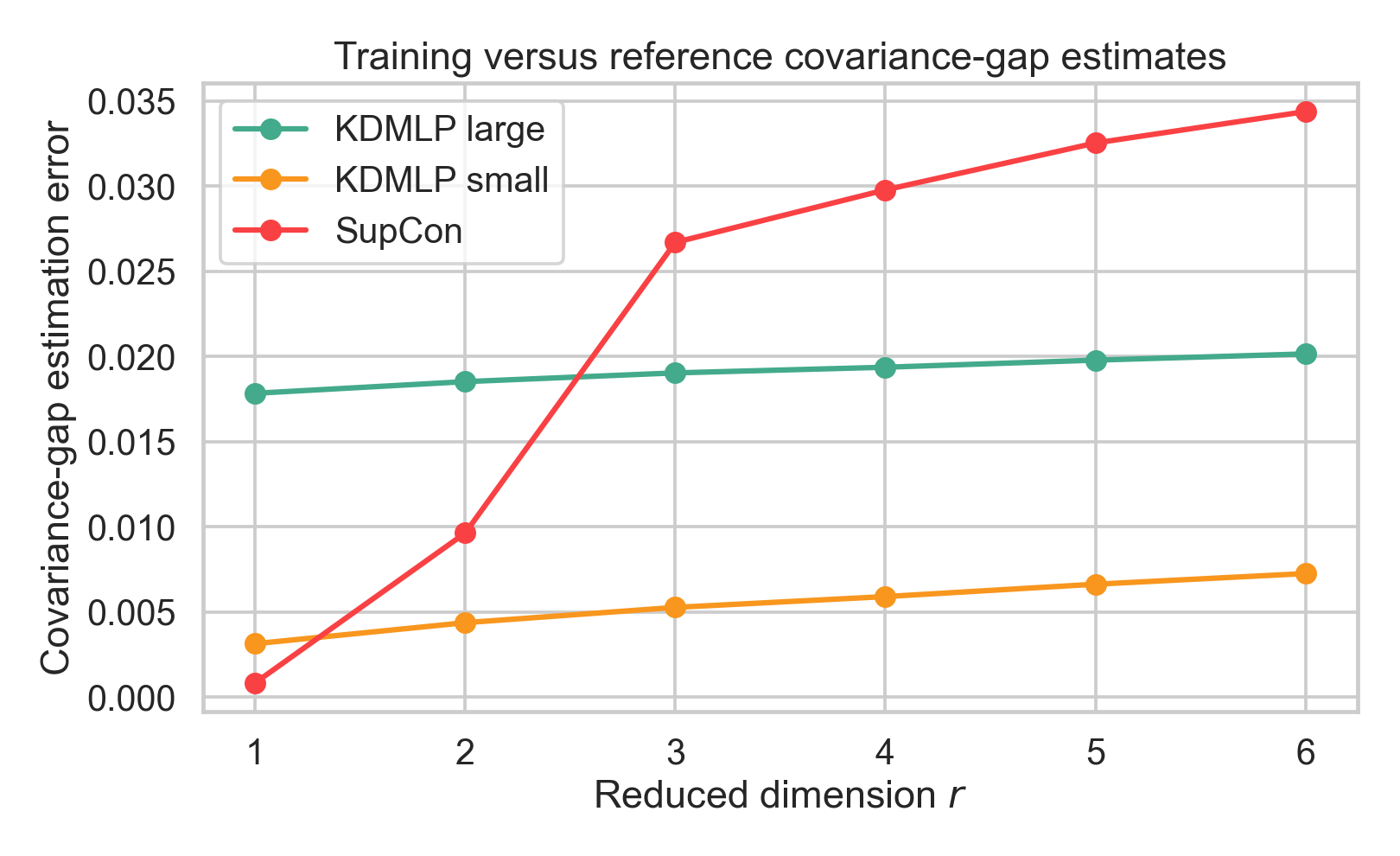}
\caption{Covariance-gap estimation error.}
\end{subfigure}
\caption{Gaussian KDMLP--SupCon comparison. Accuracy shading denotes one
standard deviation across two repetitions.}
\label{fig:gaussian-supcon}
\end{figure*}

Across the evaluated dimensions, large-$\mu$ KDMLP achieves mean test accuracies of approximately $99.9\%$, compared with $94.7\%$--$94.9\%$ for SupCon. SupCon reaches its highest mean accuracy at $r=6$, where the gap to large-$\mu$ KDMLP is approximately five percentage points. Small-$\mu$ KDMLP achieves lower accuracies at the same dimensions, showing that the final representation dimension alone does not explain the observed performance differences.

For each $r$, the reported KDMLP curves use the stage~1 kernel with the highest observed test accuracy among the candidates. These results are therefore exploratory. A confirmatory evaluation would select the kernel through validation within the training data and evaluate the selected model on a held-out test set.

\subsection{Benchmark Comparisons and Sensitivity to dimension $r$}
\label{sec:real-data-r-growth}

Binary KFDA provides only one discriminative projection direction, while KDMLP allows us to add additional directions by choosing a larger target dimension $r$. We now examine how this flexibility can improve classification performance on binary tasks from OpenML~\cite{OpenML} and CIFAR-100~\cite{krizhevsky2009cifar}.

We evaluate KDMLP at $r\in\{1,2,3,4,5,6,32,64\}$ and compare its accuracy with the fixed one-dimensional KFDA baseline. Table~\ref{tab:real-data-r-growth} presents representative results showing how retaining more directions can improve KDMLP accuracy and enable it to outperform KFDA. The OpenML and CIFAR-100 comparisons are presented in detail below.

\begin{table}[h]
    \centering
    \caption{Representative real-data cases where increasing
    $r$ helps and where it does not. The dimension attaining
    the best observed KDMLP accuracy is given in parentheses.
    ``SupCon best'' is its highest observed accuracy over
    the same dimension grid and may occur at a different
    dimension. KFDA uses $r=1$.}
    \label{tab:real-data-r-growth}

    \renewcommand{\arraystretch}{1.12}

    \begin{tabular*}{\columnwidth}{
        @{\extracolsep{\fill}}
        c l l c c c c
        @{}
    }
        \toprule
        Case
        & Domain
        & Task
        & \makecell{KDMLP at\\$r=1$}
        & \makecell{Best KDMLP\\accuracy ($r$)}
        & \makecell{SupCon\\best}
        & KFDA \\
        \midrule

        A
        & OpenML
        & sonar
        & $0.798$
        & $\mathbf{0.905}\;(r=32)$
        & $0.869$
        & $0.655$ \\

        B
        & OpenML
        & hypothyroid
        & $\mathbf{0.979}$
        & $\mathbf{0.979}\;(r=1)$
        & $0.969$
        & $0.948$ \\

        C
        & CIFAR-100
        & lion vs.\ possum
        & $0.953$
        & $\mathbf{0.992}\;(r=4)$
        & $0.945$
        & $0.984$ \\

        D
        & CIFAR-100
        & bear vs.\ palm tree
        & $\mathbf{0.992}$
        & $\mathbf{0.992}\;(r=1)$
        & $0.992$
        & $0.984$ \\

        \bottomrule
    \end{tabular*}
\end{table}

\begin{figure}[!htbp]
\centering
\includegraphics[width=0.74\columnwidth]{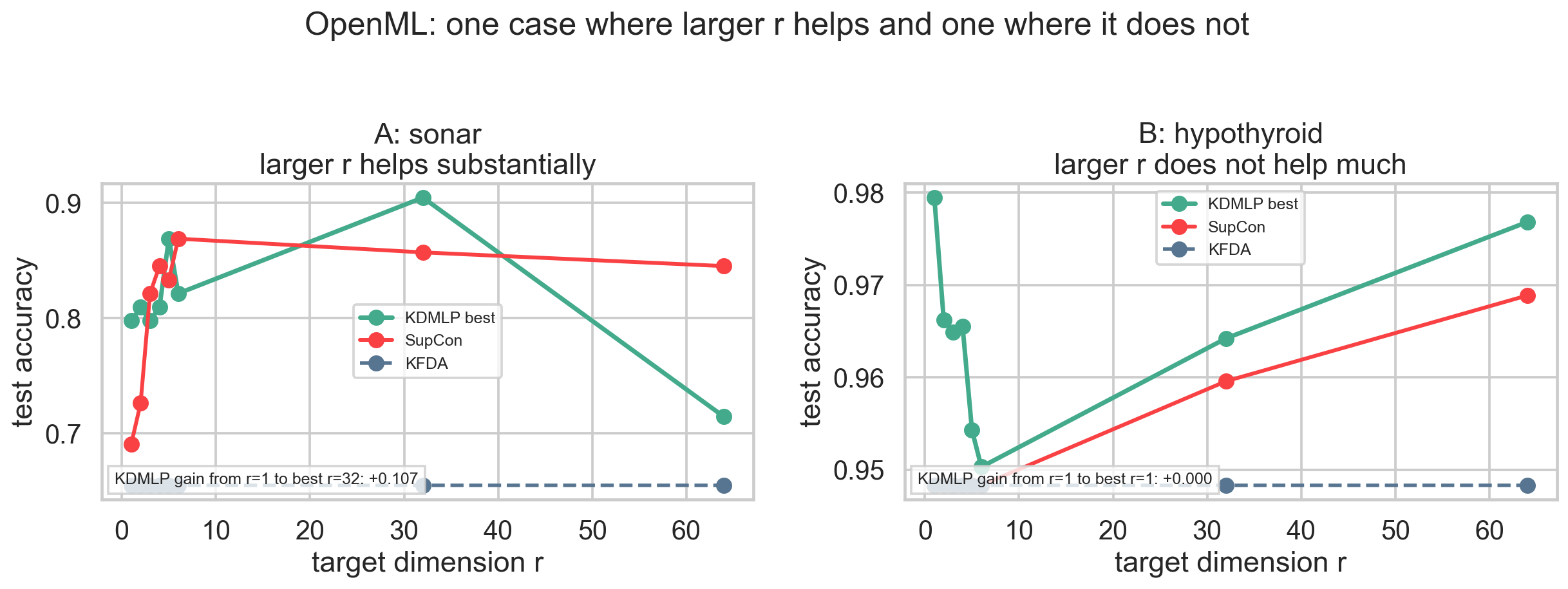}
\caption{OpenML target-dimension sensitivity.  Sonar benefits from additional
KDMLP directions, whereas hypothyroid is strongest at $r=1$.}
\label{fig:openml-r-growth}
\end{figure}

On the Sonar dataset, KDMLP's performance improved from 0.798 at $r=1$ to 0.905 at $r=32$, before declining at $r=64$; while incorporating more directions helps boost performance, an excessive number of directions introduces estimation noise, again, due to the finite-sample nature. The Hypothyroid task performed best at $r=1$. The CIFAR-100 task exhibited a similar pattern: classification performance for ``lion" vs. ``opossum" improved from 0.953 at $r=1$ to 0.992 at $r=4$, whereas performance for ``bear" vs. ``palm tree" was already near the ceiling at $r=1$. Therefore, the value of $r$ should be selected via internal validation, with a preference for smaller values of $r$ when the validation curve is essentially flat.

\begin{figure*}[!htbp]
\centering
\includegraphics[width=0.74\textwidth]{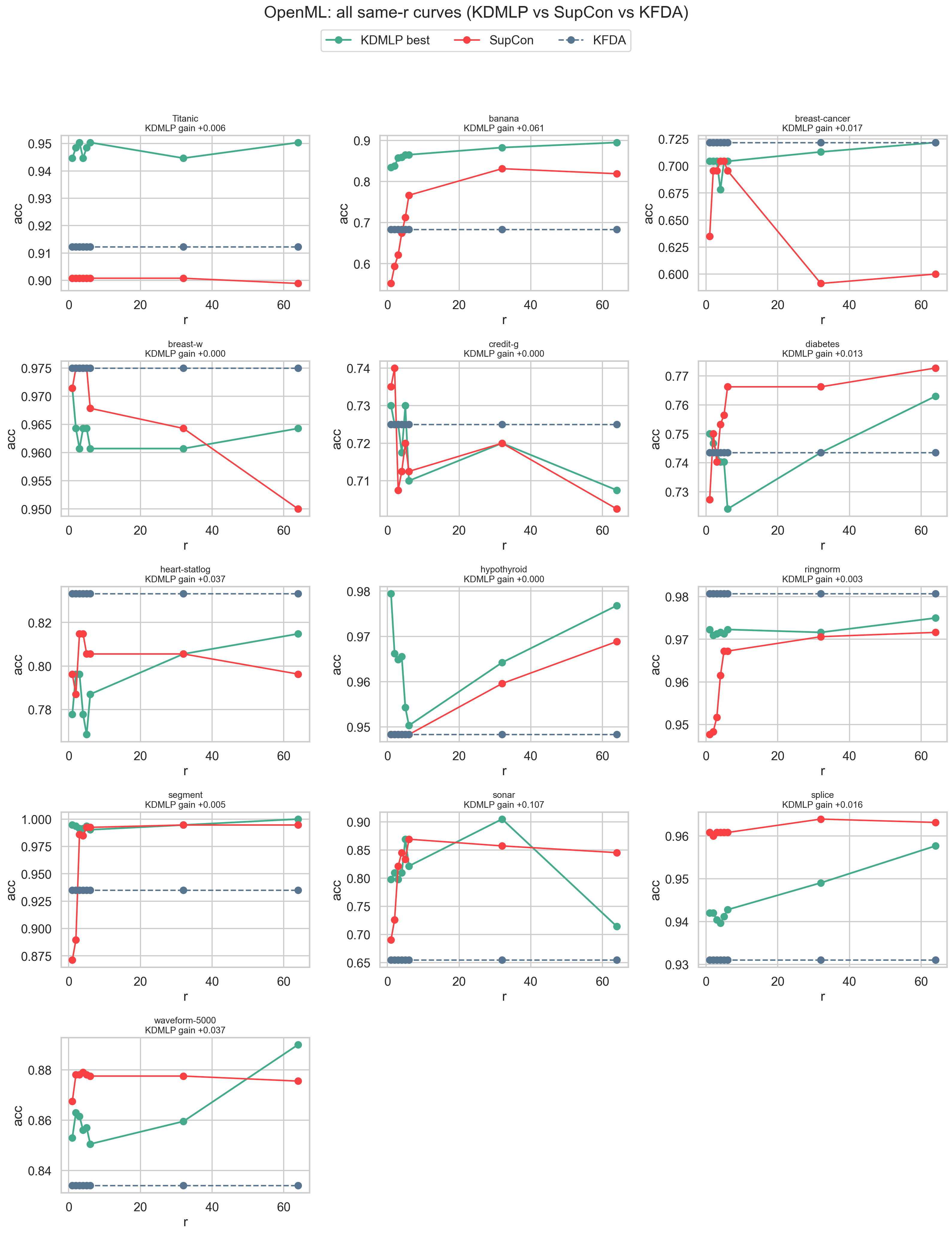}
\caption{Observed KDMLP, SupCon, and binary KFDA curves over the complete target-
dimension grid for all 13 OpenML datasets.}
\label{fig:openml-all-r-growth}
\end{figure*}

\subsubsection{OpenML comparison.}
\label{subsec:openml-supcon}
We compared KDMLP, SupCon, and KFDA across 13 OpenML tasks: breast-cancer (13), breast-w (15), credit-g (31), segment (36), diabetes (37), sonar (40), splice (46), heart-statlog (53), hypothyroid (57), waveform-5000 (60), banana (1460), ringnorm (1496), and Titanic (40945). Multi-class datasets were converted into ``one-versus-rest" tasks. Each dataset was split using stratified sampling at a $60\%/40\%$ ratio. KDMLP searched across two modes and three kernel types (linear, RBF, and Laplacian), followed by processing with a trained and validated SVM. SupCon was trained for 18 epochs and evaluated using a trained and validated logistic regression probe after applying PCA fitted to the training set.

\begin{table}[h]
    \centering
    \caption{Mean test accuracy across the 13 OpenML tasks.}
    \label{tab:openml-supcon-same-r}

    \small
    \renewcommand{\arraystretch}{1.12}

    \begin{tabular*}{\columnwidth}{
        @{\extracolsep{\fill}}
        c c c c
        @{}
    }
        \toprule
        \(r\) & Best KDMLP & SupCon & KFDA \\
        \midrule

        \(1\)  & \(\mathbf{0.8655}\) & \(0.8156\) & \(0.8368\) \\
        \(2\)  & \(\mathbf{0.8668}\) & \(0.8302\) & \(0.8368\) \\
        \(3\)  & \(\mathbf{0.8665}\) & \(0.8463\) & \(0.8368\) \\
        \(4\)  & \(\mathbf{0.8627}\) & \(0.8550\) & \(0.8368\) \\
        \(5\)  & \(\mathbf{0.8698}\) & \(0.8580\) & \(0.8368\) \\
        \(6\)  & \(0.8638\) & \(\mathbf{0.8639}\) & \(0.8368\) \\
        \(32\) & \(\mathbf{0.8780}\) & \(0.8617\) & \(0.8368\) \\
        \(64\) & \(\mathbf{0.8716}\) & \(0.8583\) & \(0.8368\) \\

        \bottomrule
    \end{tabular*}
\end{table}

When $r=32$, the average accuracy of KDMLP exceeds that of SupCon and KFDA by $0.0162$ and $0.0412$, respectively; the win/tie/loss records are $6/3/4$ against SupCon and $7/1/5$ against KFDA. When $r=64$, the corresponding results are $10/0/3$ and $8/1/4$. Dataset-level plots reveal that these overall performance gains exhibit heterogeneity: the *banana* dataset shows steady improvement, the *sonar* dataset peaks at $r=32$, the *hypothyroid* dataset favors smaller $r$ values, and the *ringnorm* dataset maintains a performance level close to its upper limit.

\begin{figure}[!htbp]
\centering
\includegraphics[width=0.62\linewidth]{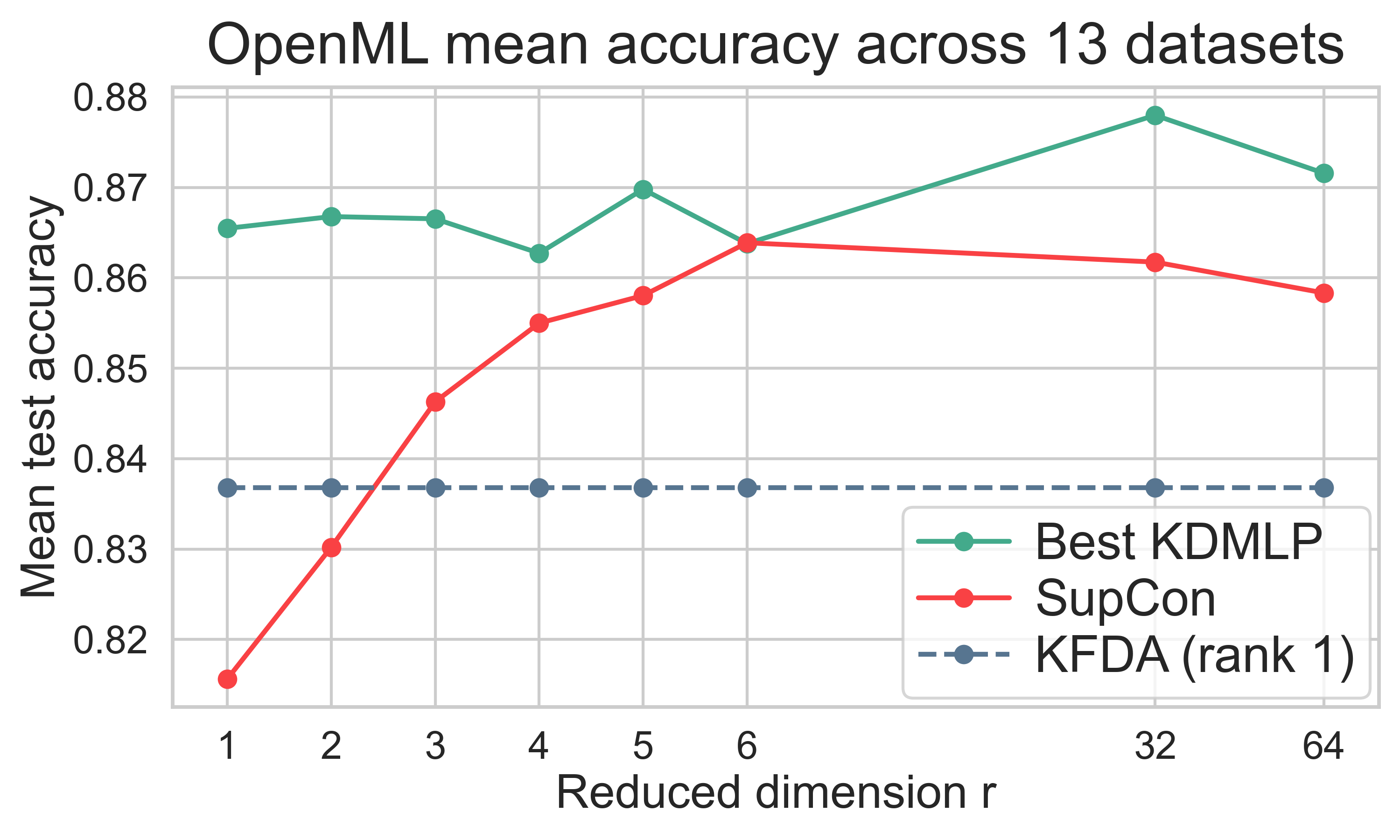}
\caption{Mean same-$r$ accuracy across the 13 OpenML tasks.}
\label{fig:openml-supcon-mean}
\end{figure}

\begin{figure*}[!htbp]
\centering
\includegraphics[width=0.74\textwidth]{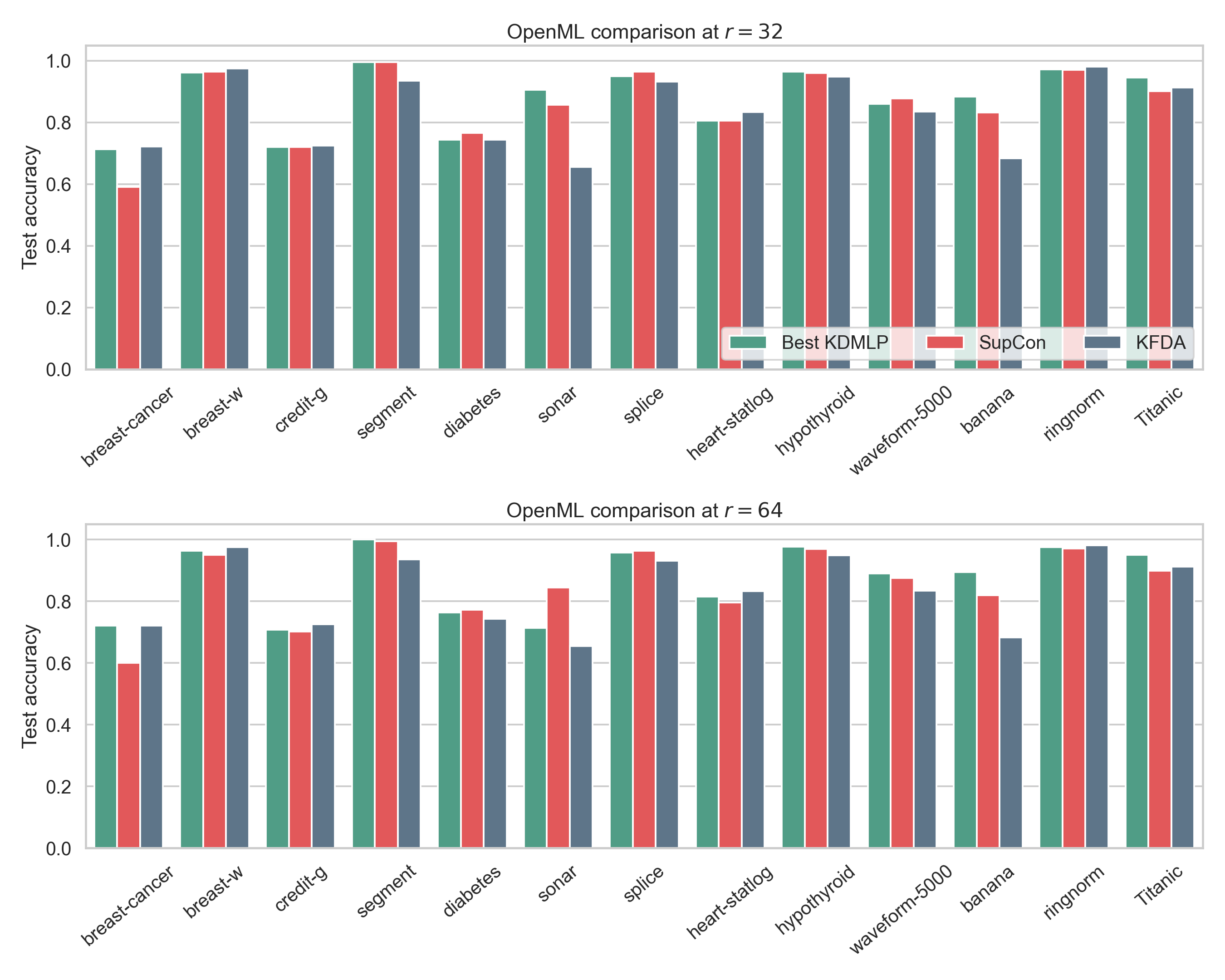}
\caption{Dataset-level test accuracy at $r=32$ (upper panel) and $r=64$
(lower panel).  The two dimensions are shown separately and are not averaged.}
\label{fig:openml-supcon-high-dim}
\end{figure*}

\begin{figure*}[!htbp]
\centering
\includegraphics[width=0.74\textwidth]{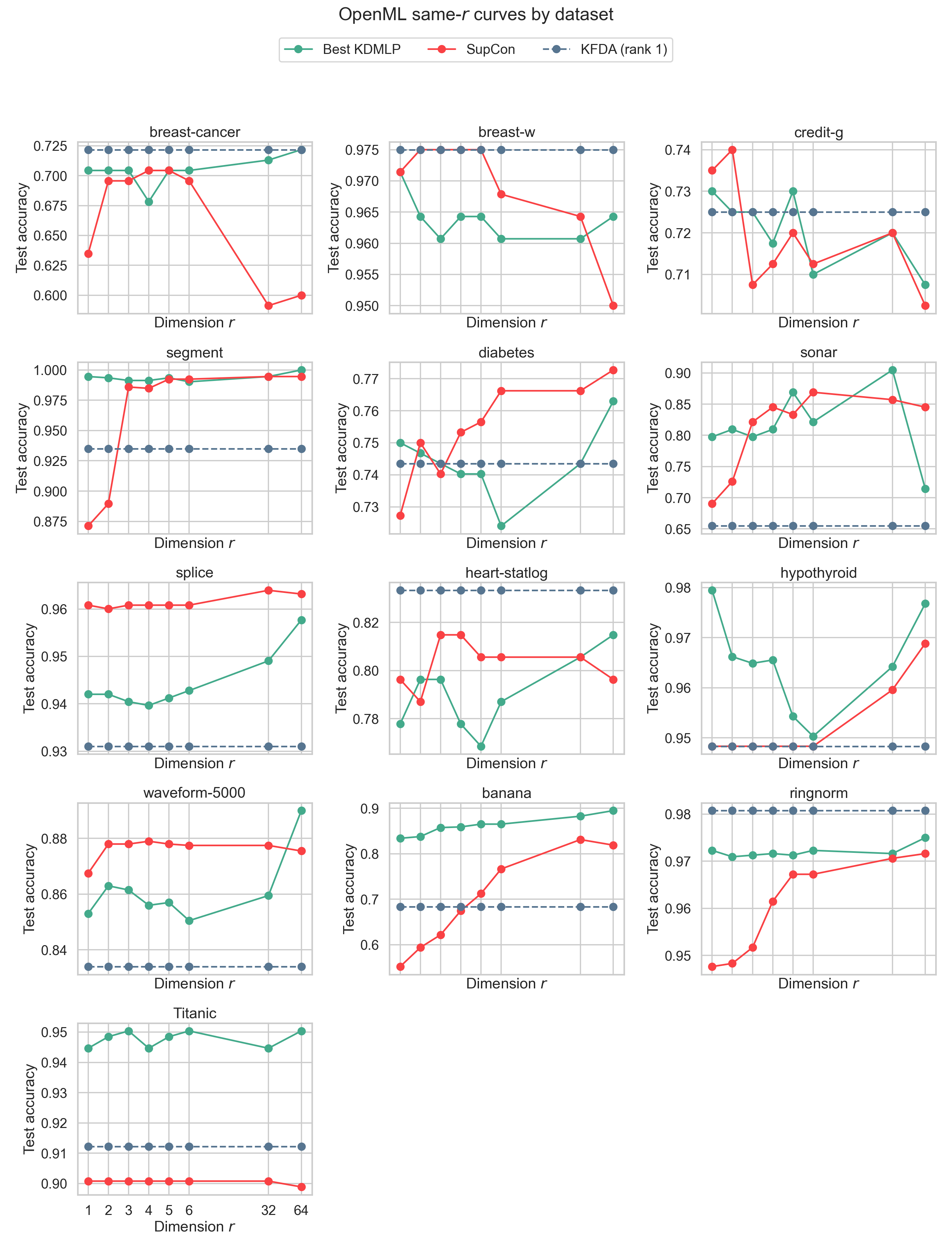}
\caption{Same-$r$ curves for KDMLP, SupCon, and rank-one KFDA on all 13 OpenML
datasets.}
\label{fig:openml-supcon-all}
\end{figure*}

\subsubsection{Feature-level CIFAR-100 comparison.}
\label{sec:cifar100-supcon}

Each CIFAR-100 image is mapped to a vector $f_i\in\mathbb{R}^{512}$ using a frozen ResNet-18 model pre-trained on ImageNet. Consequently, both KDMLP and SupCon receive the same fixed visual features; this implies a comparison of feature-level dimensionality reduction effectiveness rather than an end-to-end SupCon benchmark. For each binary classification task, we sample 80 images per class and conduct experiments using two stratified splits ($60\%$ training set, $40\%$ test set). Each learned transformation is fitted using only 96 training features and subsequently applied to 64 held-out test features.

For the CIFAR-100 comparisons, KDMLP searches over linear, RBF, Laplacian, second-order polynomial, and sigmoid kernels in stage~1. SupCon configuration parameters include: Gaussian feature noise with a standard deviation of 0.04, a feature dropout rate of 0.10, a batch size of 128, a learning rate of $10^{-3}$, weight decay of $10^{-4}$, and 10 training epochs. After dimensionality reduction to a target dimension $r$, both methods employ logistic regression for classification, with the regularization parameter $C\in\{0.1, 1, 10\}$ selected via 3-fold cross-validation on the training set.

The preliminary screening phase examined 18 binary classification tasks, involving a single experimental run, three kernel functions, target dimensions $r\in\{1, 2, 3, 4\}$, and 6 SupCon training epochs. Ultimately, we retained four classification tasks—where saturation had not been reached, and KDMLP outperformed SupCon (i.e., a positive performance gap existed)—for a subsequent detailed study involving two experimental runs. For each binary task, we report results at the tested dimension $r$ where KDMLP achieves its largest observed mean test-accuracy advantage over SupCon. This dimension need not maximize KDMLP accuracy alone. Table~\ref{tab:cifar100-supcon} compares both methods at the selected dimension, with one-dimensional KFDA included as a reference.

\begin{table}[h]
    \centering
    \caption{Feature-level CIFAR-100 comparison using the same frozen features. KDMLP and SupCon use the same final dimension $r$, while KFDA uses one dimension. Values are reported as the mean $\pm$ sample standard deviation over two repetitions.}
    \label{tab:cifar100-supcon}

    \renewcommand{\arraystretch}{1.12}

    \begin{tabular*}{\columnwidth}{
        @{\extracolsep{\fill}}
        c l c c c c c
        @{}
    }
        \toprule
        Label
        & Binary task
        & \(r\)
        & KDMLP
        & SupCon
        & KFDA
        & \makecell{KDMLP\\\(-\)SupCon} \\
        \midrule

        A
        & Lion vs.\ possum
        & \(4\)
        & \(\mathbf{0.992\pm0.011}\)
        & \(0.930\pm0.033\)
        & \(0.984\pm0.000\)
        & \(+0.063\) \\

        B
        & Bee vs.\ spider
        & \(64\)
        & \(\mathbf{0.898\pm0.011}\)
        & \(0.859\pm0.022\)
        & \(0.852\pm0.033\)
        & \(+0.039\) \\

        C
        & Bear vs.\ palm tree
        & \(64\)
        & \(\mathbf{0.984\pm0.022}\)
        & \(0.969\pm0.022\)
        & \(0.984\pm0.022\)
        & \(+0.016\) \\

        D
        & Palm tree vs.\ train
        & \(5\)
        & \(\mathbf{0.953\pm0.000}\)
        & \(0.938\pm0.000\)
        & \(0.930\pm0.033\)
        & \(+0.016\) \\

        \bottomrule
    \end{tabular*}
\end{table}

\begin{figure}[!htbp]
\centering
\includegraphics[width=0.52\linewidth]{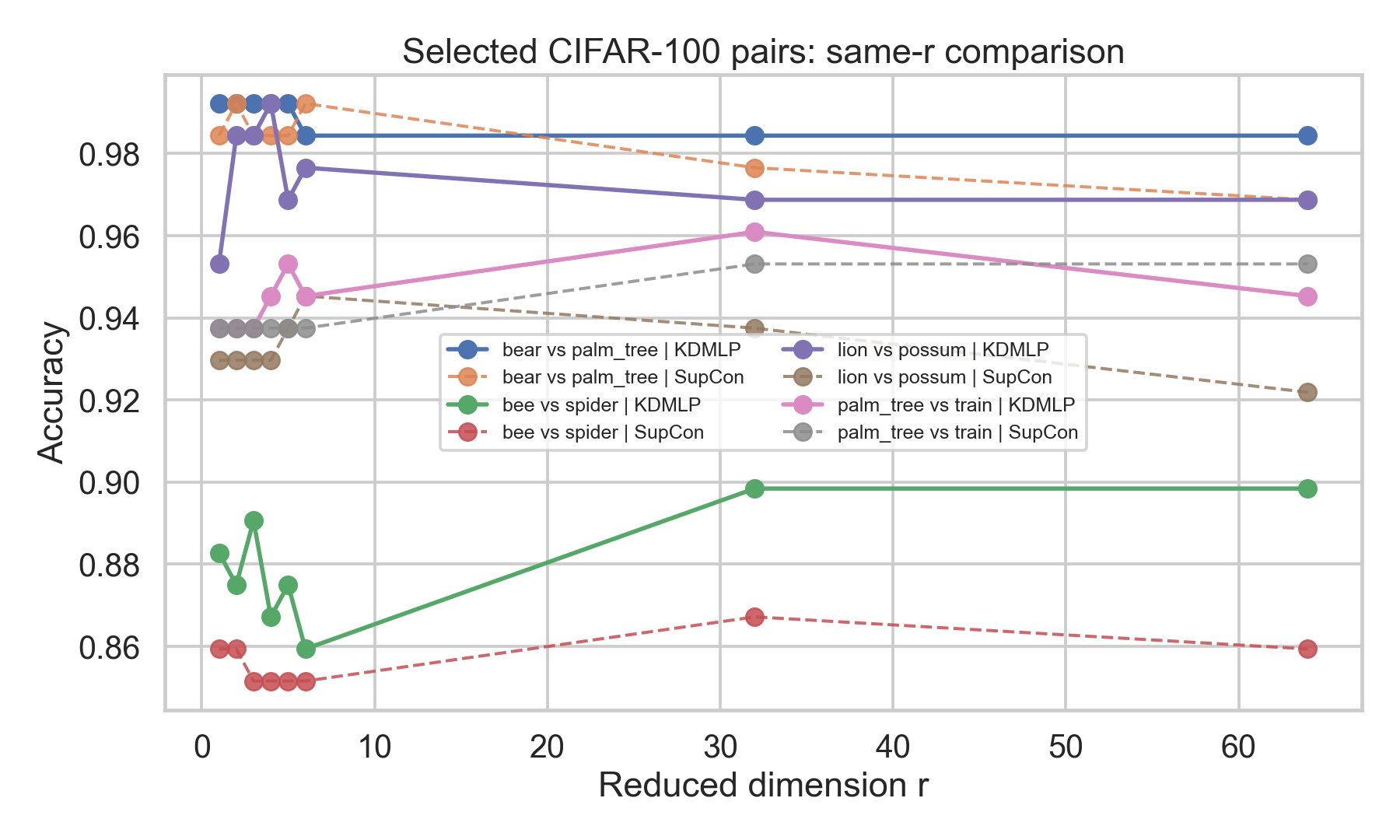}
\caption{Dimension-matched KDMLP and SupCon curves for the four selected
CIFAR-100 tasks.}
\label{fig:cifar100-supcon-overview}
\end{figure}

\begin{figure*}[!htbp]
\centering
\begin{subfigure}[h]{0.49\textwidth}
\centering
\includegraphics[width=0.76\linewidth]{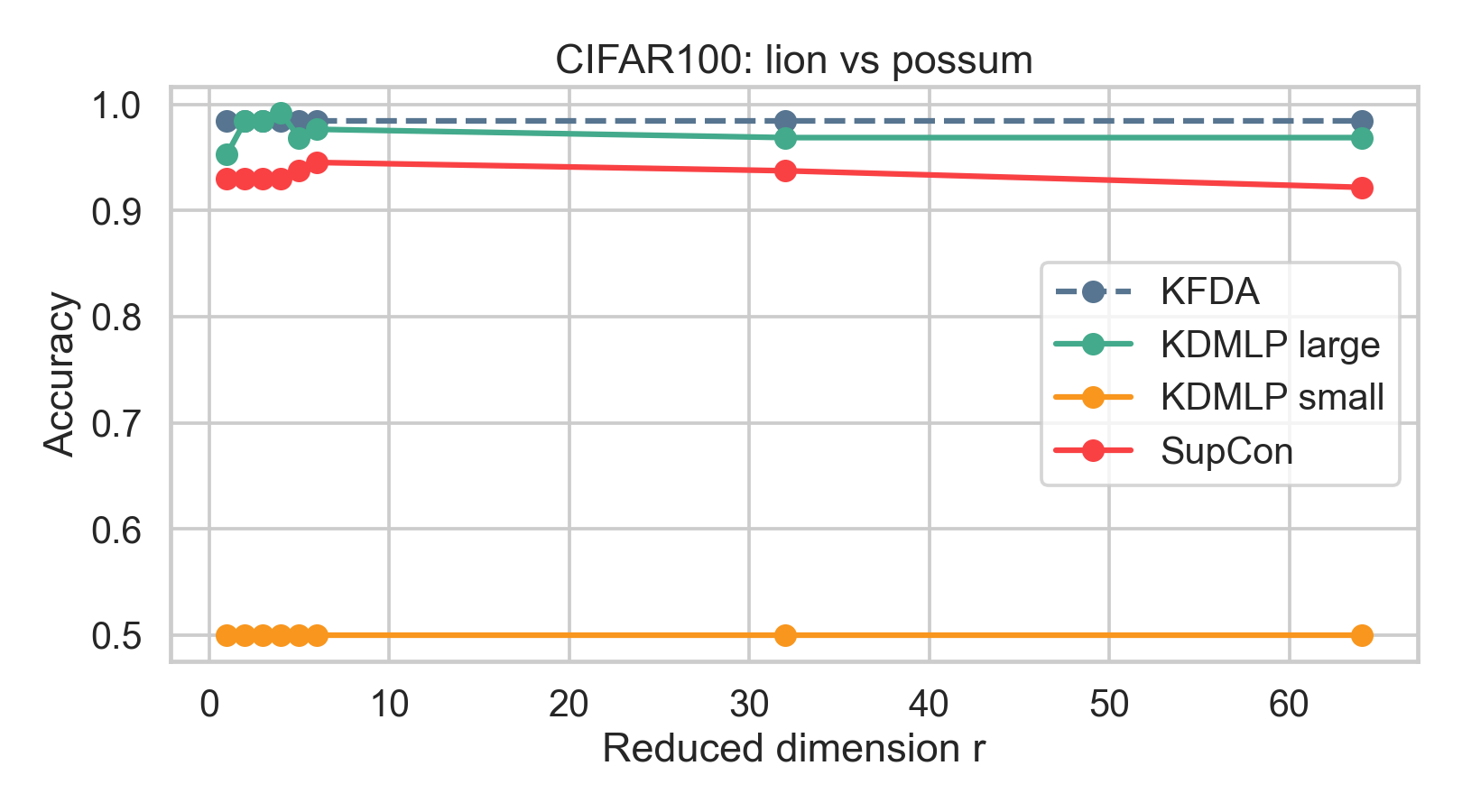}
\caption{Lion versus possum.}
\label{fig:cifar100-lion-possum}
\end{subfigure}
\hfill
\begin{subfigure}[h]{0.49\textwidth}
\centering
\includegraphics[width=0.76\linewidth]{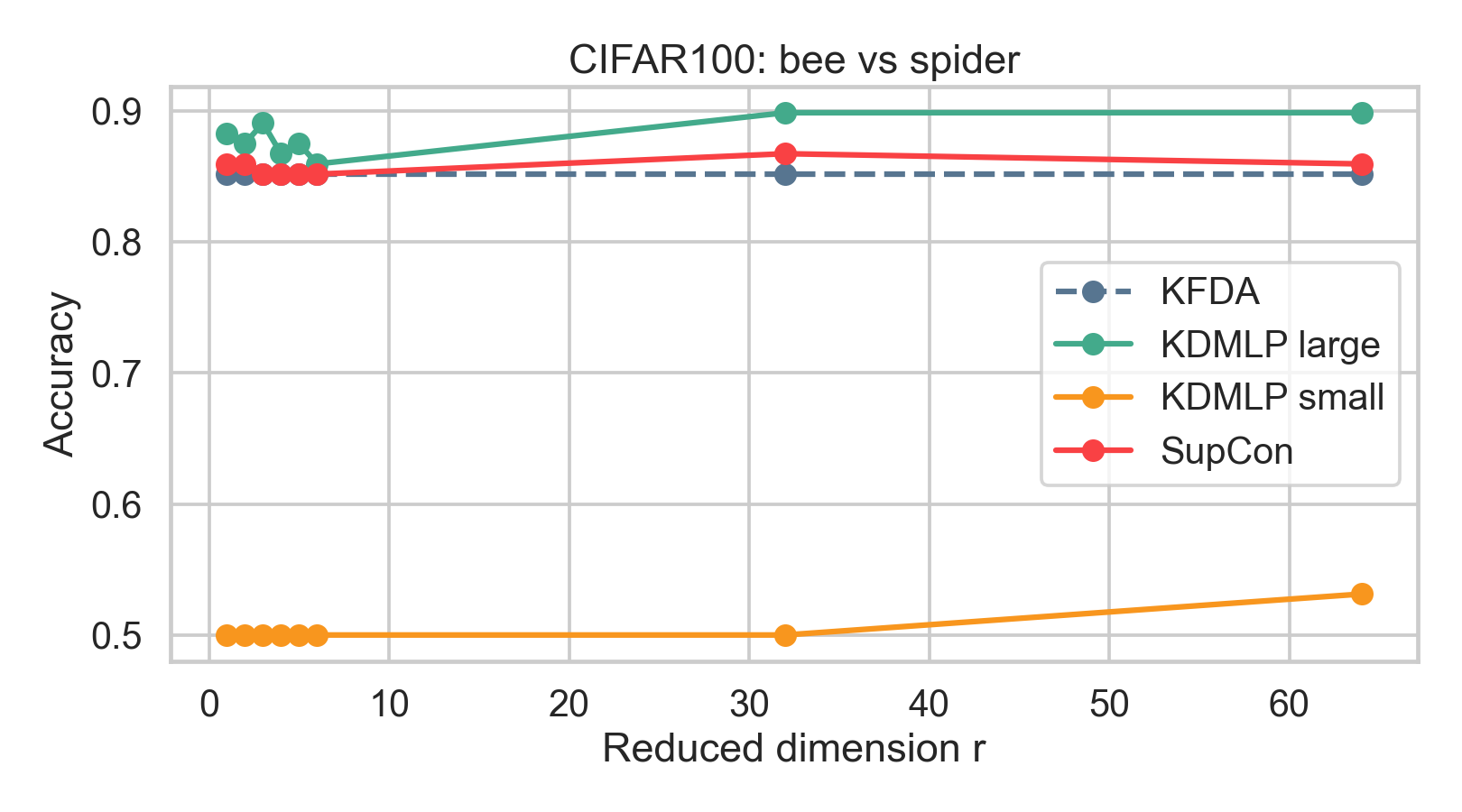}
\caption{Bee versus spider.}
\label{fig:cifar100-bee-spider}
\end{subfigure}

\medskip

\begin{subfigure}[h]{0.49\textwidth}
\centering
\includegraphics[width=0.76\linewidth]{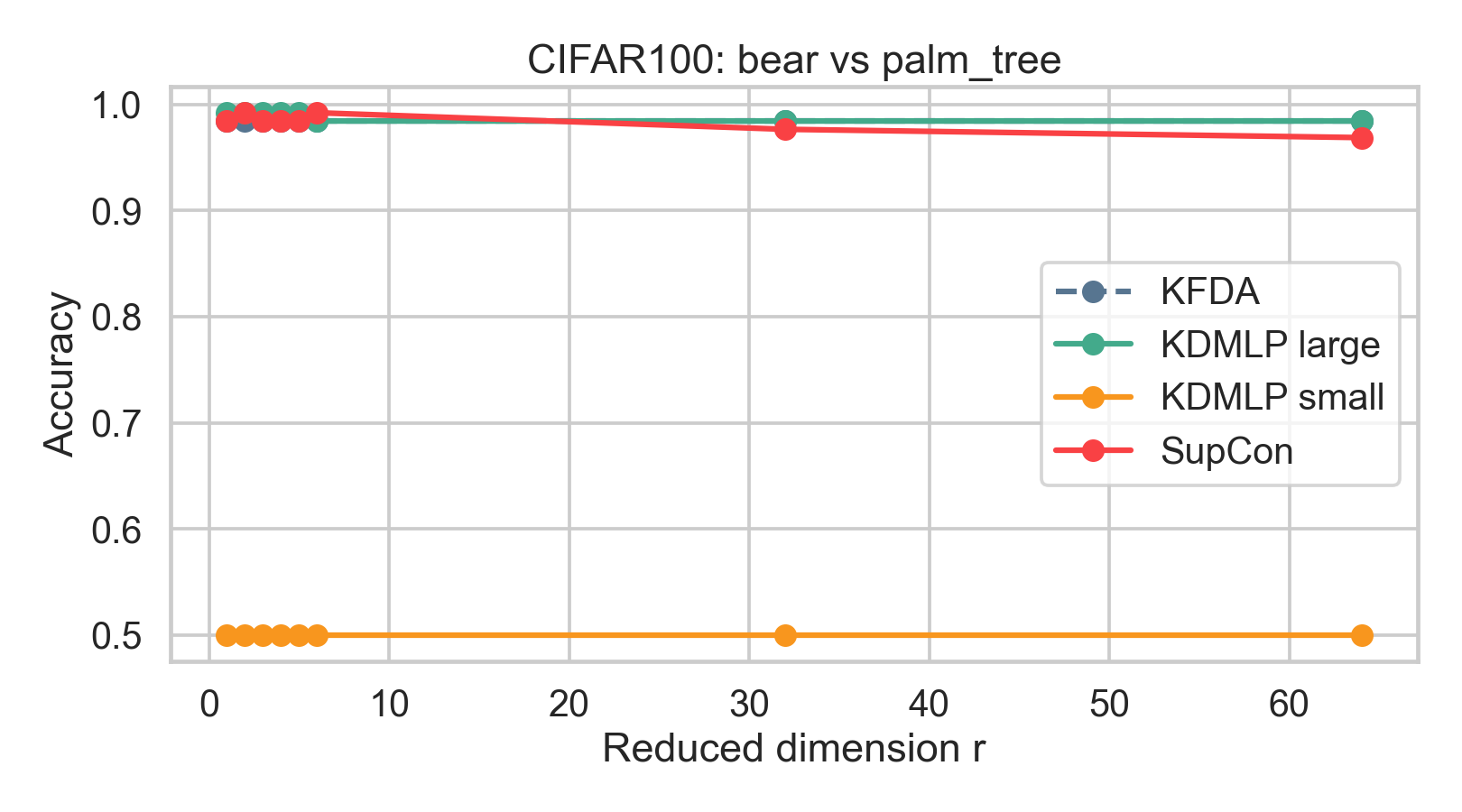}
\caption{Bear versus palm tree.}
\label{fig:cifar100-bear-palm}
\end{subfigure}
\hfill
\begin{subfigure}[h]{0.49\textwidth}
\centering
\includegraphics[width=0.76\linewidth]{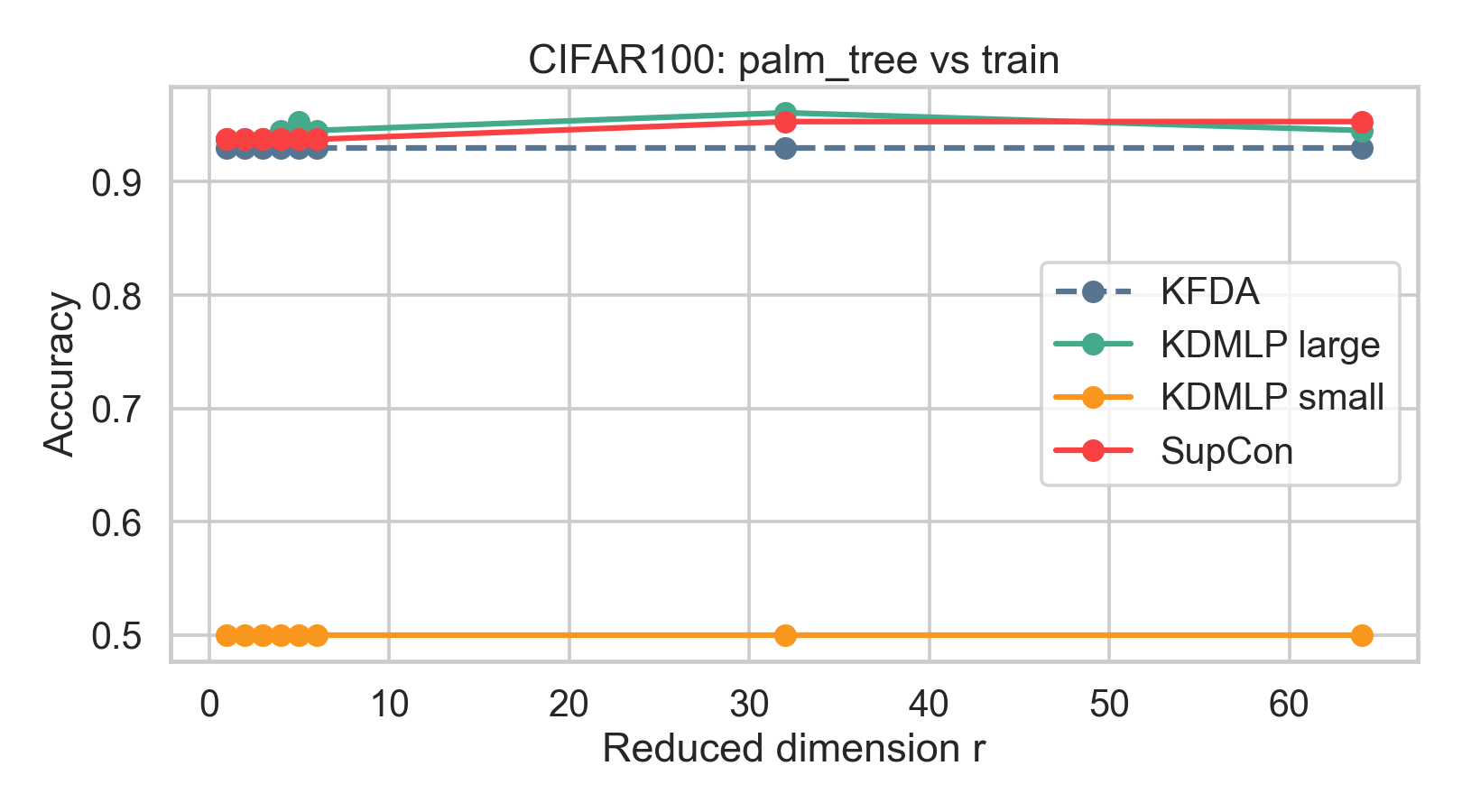}
\caption{Palm tree versus train.}
\label{fig:cifar100-palm-train}
\end{subfigure}
\caption{Pair-level curves separating the two KDMLP regimes and including the
rank-one KFDA reference.}
\label{fig:cifar100-supcon-details}
\end{figure*}

The comparison between ``Lion" and ``Opossum" demonstrates the most pronounced low-dimensional gain: KDMLP’s metric rises from 0.953 at $r=1$ to 0.992 at $r=4$, outperforming SupCon by 6.3 percentage points at the same $r$ value. The ``Bee" vs. ``Spider" comparison benefits from retaining more dimensions, reaching 0.898 at $r=32$ and $r=64$. The ``Bear" vs. ``Palm Tree" comparison approaches its performance ceiling as early as $r=1$; the reported $r=64$ reflects the point of maximum disparity between KDMLP and SupCon, rather than an improvement in KDMLP as $r$ increases. The ``Palm Tree" vs. ``Train" comparison shows a more modest advantage. In all four cases, the selected solutions correspond to large $\mu$ values, indicating significant separation in the means of the frozen ResNet features.

\subsubsection{Scope of the real-data evidence.}

The comprehensive OpenML scan and the pairwise comparative study on CIFAR-100 constitute descriptive analyses. The OpenML experiments relied on a single data split—fitting unsupervised tabular data preprocessing steps prior to the split—and involved retrospectively selecting the optimal KDMLP kernel function or mechanism for each $r$ value, alongside employing different downstream probing methods for KDMLP/KFDA versus SupCon. Similarly, the pairwise combinations and the selection of $r$ values for CIFAR-100 were based on exploratory scanning, with only two experimental repetitions performed. %

\subsection{Partially Pooled KDMLP numerical results}
\label{subsec:pooled_numerical_results}

\subsubsection{Numerical Verification}

We independently implemented the matching KFDA and the ``large-mean" KDMLP endpoints for $\gamma=1$ and $r=1$. The experiment involved two Gaussian mechanisms, four Stage-1 kernel functions, and five independent sampling runs, resulting in a total of 40 paired evaluations. The results show that the minimum absolute projection correlation is approximately $1-2\times10^{-16}$, while both the maximum sign-aligned relative projection error and the maximum difference in test accuracy are zero. Therefore, any discrepancies previously observed at $\gamma=1$ stemmed from differences in covariance normalization methods or ridge regression conventions, rather than issues with the mathematical objective itself.

\begin{figure}[!htbp]
\centering
\includegraphics[width=0.76\linewidth]{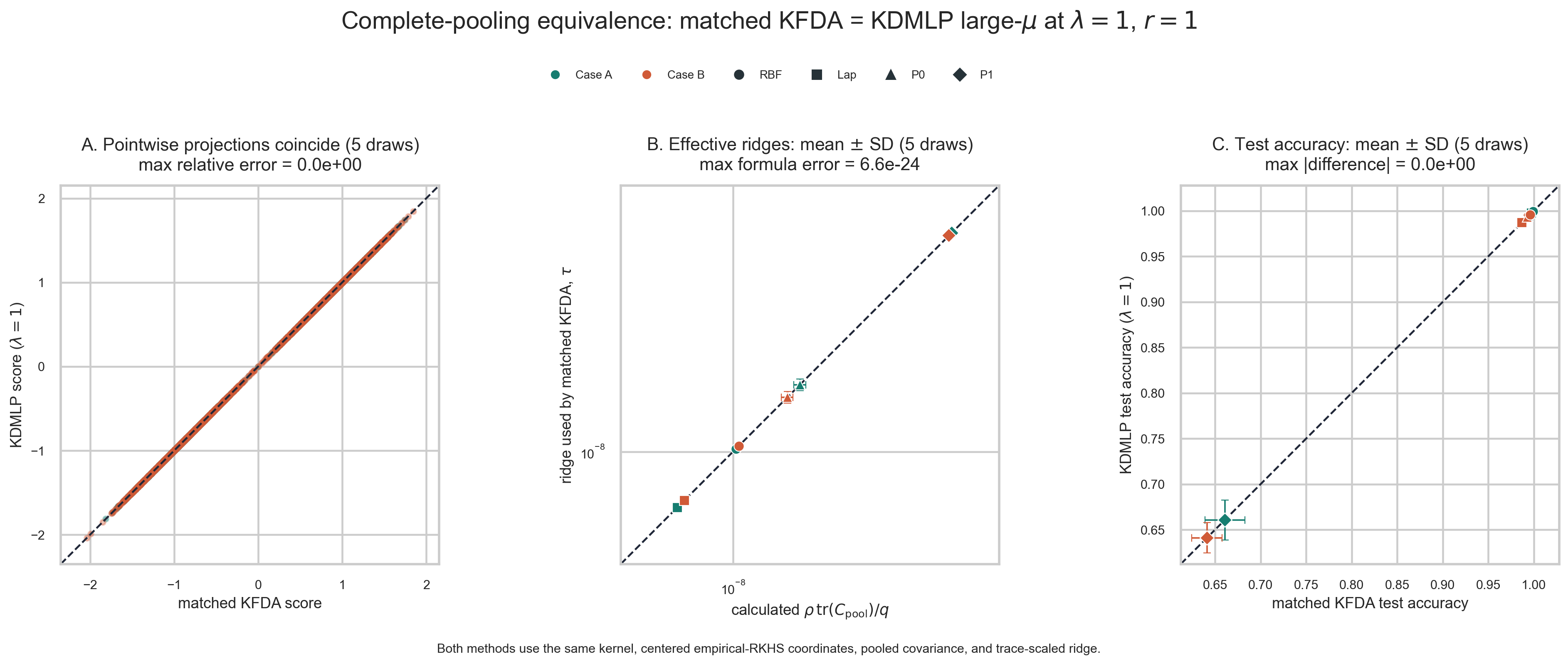}
\caption{Direct verification of the complete-pooling equivalence. The two methods have identical projection directions, effective ridges, and downstream accuracies across five independent draws.}
\label{fig:kfda-endpoint-equivalence}
\end{figure}

\subsubsection{Repeated OpenML Evaluation}
For OpenML, we employ three independent $60/40$ train/test splits stratified by class. For each split, dataset, pooling weight $\gamma$, and KDMLP branch $b \in \{\text{large-}\mu, \text{small-}\mu\}$, we use cross-validation on the training set to select the Stage-1 kernel function and keep it fixed across different values of $r$. Letting $A_s^{(b)}(\gamma,r)$ denote the test accuracy of the KDMLP on split $s$, the results we report are
\[
\overline A^{(b)}(\gamma,r)
=
\frac{1}{3}\sum_{s=1}^{3}A_s^{(b)}(\gamma,r),
\qquad
A_{\max}^{(b)}(\gamma,r)
=
\max_{1\leq s\leq3}A_s^{(b)}(\gamma,r).
\]

\begin{figure}[!htbp]
\centering
\includegraphics[width=0.60\linewidth]{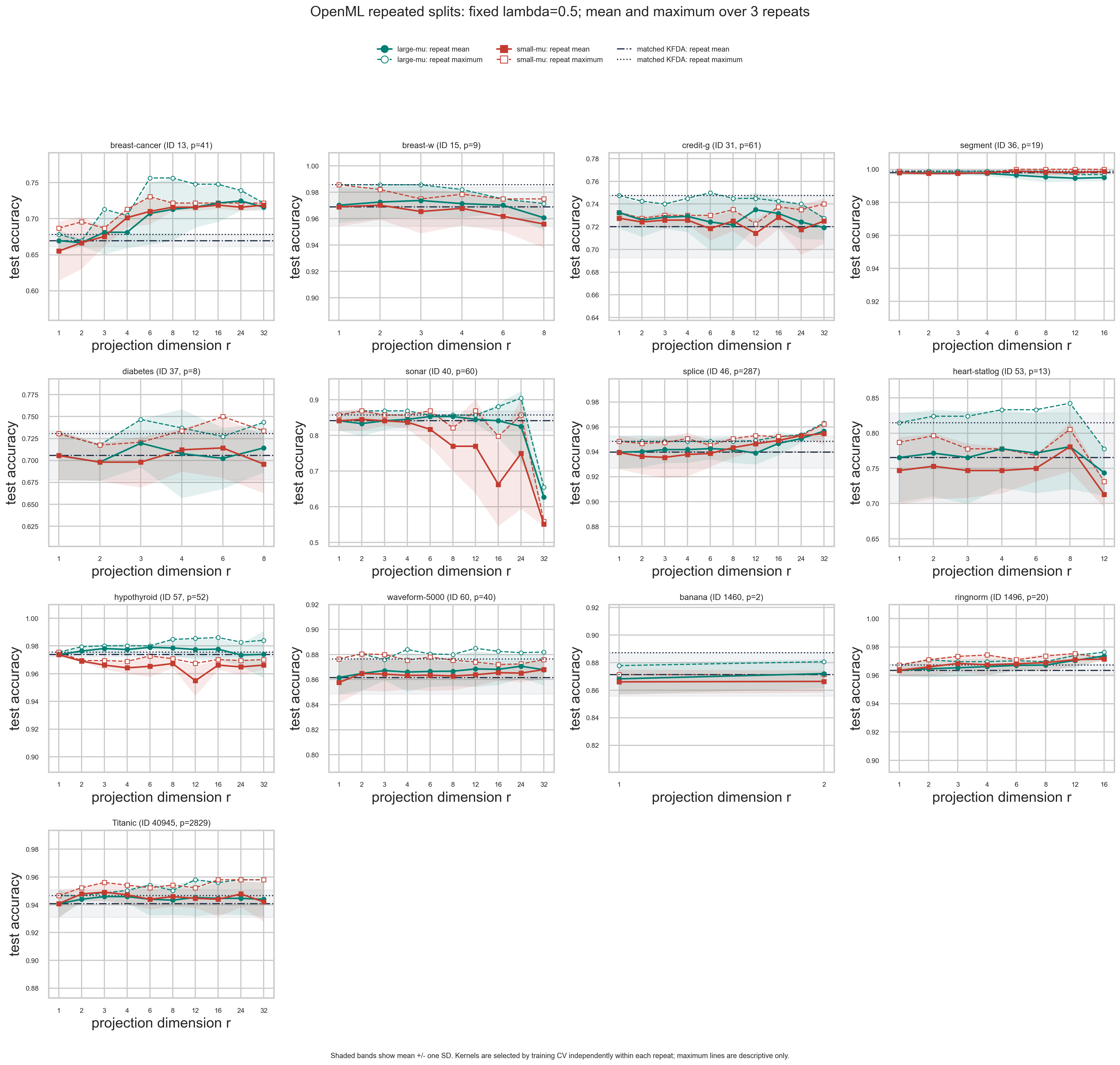}
\caption{Repeated OpenML comparison at pooling weight $\gamma=0.5$. Large-mean KDMLP, small-mean KDMLP, and matched KFDA are summarized over three independent splits.}
\label{fig:openml-repeated}
\end{figure}

The corresponding KFDA results were calculated using a matched combination of a ``first-stage kernel function" and the ``ridge regression convention." In Figure \ref{fig:openml-repeated}, the solid line represents the average test accuracy $\overline A$, the dashed line represents $A_{\max}$, and the shaded area indicates one sample standard deviation. The maximum values serve merely as a descriptive upper envelope and are not used as unbiased estimates of generalization performance.

\section{Conclusion}
This paper developed regularized kernel divergence-maximizing linear projection (KDMLP) for binary supervised dimensionality reduction. KDMLP extends DMLP to a reproducing kernel Hilbert space while retaining its explicit use of discriminative information contained in both class means and class-specific covariance structures. By representing projection directions in the empirical feature span, we expressed the generalized covariance eigenvalue problem, mean-dependent quantities, and out-of-sample projections entirely in terms of finite-dimensional Gram matrices. Ridge regularization addresses the singularity of finite-sample covariance operators and makes the required inverse and generalized eigenvalue computations well defined. The mean-protected and full-score formulations provide two complementary mechanisms for combining mean- and covariance-based information.

To address the uncertainty associated with estimating separate class covariance operators from finite samples, we introduced partially pooled DMLP and KDMLP. The pooling parameter continuously shrinks the class-specific covariance estimates toward a common pooled estimate, thereby controlling the extent to which empirical covariance differences influence the learned representation. With no pooling, the framework reduces to the corresponding regularized DMLP or KDMLP formulation. With complete pooling and a nonzero empirical mean difference, the one-dimensional mean-protected formulation recovers the regularized binary FDA or KFDA direction under matched covariance, centering, and ridge conventions. The numerical endpoint experiment confirms this equivalence.

The experiments illustrate both the potential benefit and the finite-sample cost of covariance-sensitive dimensionality reduction. The synthetic results show that covariance information can provide substantial discrimination when class separation is not adequately described by mean differences alone. The OpenML and frozen-feature CIFAR-100 studies further indicate that retaining multiple projection directions can improve performance on some tasks, but not uniformly: additional directions may also capture covariance-estimation noise. The kernel, ridge parameter, pooling strength, and target dimension should therefore be selected using training-data validation.

Future work includes repeated nested evaluation with matched downstream classifiers, data-adaptive pooling rules, extensions to multiclass problems, scalable kernel approximations, and further theoretical analysis of covariance-estimation error and regularization.

\ifCLASSOPTIONcaptionsoff
  \newpage
\fi

\FloatBarrier %
\bibliographystyle{plain}
\bibliography{references}

\end{document}